\documentclass[10pt,twocolumn,letterpaper]{article}

\usepackage[pagenumbers]{cvpr} 

\usepackage{etoc}
\usepackage{microtype}                      
\usepackage{multirow}
\usepackage{colortbl}
\usepackage{algorithm}
\usepackage{algpseudocode}
\usepackage{tikz}
\usetikzlibrary{positioning,fit,backgrounds,arrows.meta}

\newcommand{\method}{SCoRE\xspace}

\DeclareMathOperator*{\argmax}{arg\,max}
\definecolor{ourgray}{gray}{0.90}

\definecolor{cvprblue}{rgb}{0.21,0.49,0.74}
\usepackage[pagebackref,breaklinks,colorlinks,allcolors=cvprblue]{hyperref}

\hypersetup{
    colorlinks=true,
    urlcolor=purple     
}

\def\paperID{****} 
\def\confName{CVPR}
\def\confYear{2029}

\usepackage{soul}
\usepackage{xcolor}
\usepackage{booktabs}        
\usepackage{multirow}      
\usepackage{graphicx}       
\usepackage{subcaption}      
\usepackage[table]{xcolor}   
\usepackage{adjustbox} 
\usepackage{amsmath}
\usepackage[most]{tcolorbox}
\usepackage{tikz}
\usetikzlibrary{arrows.meta, positioning, backgrounds, fit}

\setstcolor{red}
\soulregister\cite7
\soulregister\method0

\title{Hit or Miss? Synthetic In-Context Demonstrations for Spatial Reasoning in Vision-Language Models}

\author{Davide Fiorentini\\
University of Bergamo\\
\and
Saptarshi Neil Sinha\\
Fraunhofer IGD, Darmstadt\\
\and
Subhankar Roy\\
University of Bergamo\\
}

\begin{document}
\maketitle

\etocdepthtag.toc{mainpaper}

\begin{abstract}
Vision-language models (VLMs) recognize objects well but remain unreliable at spatial reasoning, and whether synthetic exemplars improve reasoning on real images remains unclear. We introduce SCoRE (Spatial Consensus-based Rationale Extraction), a training-free framework that transforms synthetic tasks into worked examples by selecting the best-grounded rationale from $K$ VLM-generated trajectories following spatial grounding, spatial projection, and deduction, using ground-truth agreement or majority consensus. Across four 4–7B VLMs on EmbSpatial-Bench and SpatialMQA, the best configuration achieves the highest accuracy in seven of eight model–benchmark pairs, with a 13.1-point gain for the weakest zero-shot model, although improvements elsewhere remain within statistical uncertainty and require calibration. Beyond accuracy, SCoRE improves answer stability, recovers otherwise unusable responses, and reduces answer-letter bias. Ablations show that a single demonstration, a small sampling budget, label-free consensus, and even the simplest synthetic source can suffice, suggesting that demonstration structure matters more than content. We will open source the code and datasets at \url{https://github.com/lavi-unibg/synthetic-in-context-learning}.
\end{abstract}
  
\section{Introduction}
\label{sec:intro}
While Vision-Language Models (VLMs) have made remarkable progress in interpreting images and describing complex scenes in natural language~\cite{liu2024llavanext,wang2024qwen2vl,bai2025qwen25vl}, their ability to reason about spatial relationships remains a miss.
In particular, they fail when a question hinges on \emph{where} things are: left/right confusions, depth ordering, and viewpoint changes~\cite{kamath2023whatsup,internspatial2025}, limiting their use in embodied and robotic control~\cite{ma2024vlasurvey,song2025robospatial}.
Proposed causes include global contrastive pretraining~\cite{radford2021clip,chen2025cloc}, semantic embeddings that dominate positional signal~\cite{iclrblog2026spatialawareness}, and misplaced visual attention~\cite{chen2025adaptvis}.
Existing remedies to limited spatial reasoning\footnote{Here, ``spatial reasoning'' refers to understanding scene configurations, without necessarily generating explicit reasoning tokens.}
involve retraining the model on spatial data~\cite{chen2024spatialvlm,song2025robospatial,hu2025g2vlm}.
Instead, we ask whether such capabilities can be recovered \emph{at inference time}, with frozen weights, through in-context learning (ICL) \cite{brown2020language}.

\begin{figure}[t]
    \centering
    \resizebox{\columnwidth}{!}{%
    \begin{tikzpicture}[
        font=\small,
        >=Stealth,
        input/.style={
            draw=black!45,
            rounded corners=3pt,
            fill=white,
            align=center,
            text width=3.3cm,
            minimum height=2.05cm,
            inner sep=5pt,
            anchor=south
        },
        demo/.style={
            input,
            draw=blue!45,
            fill=blue!5
        },
        rationale/.style={
            input,
            draw=orange!65!black,
            fill=orange!8
        },
        model/.style={
            draw=black!60,
            rounded corners=3pt,
            fill=black!7,
            align=center,
            text width=3.3cm,
            minimum height=0.65cm,
            inner sep=5pt,
            font=\small\bfseries
        },
        answer/.style={
            draw=black!45,
            rounded corners=3pt,
            fill=white,
            align=center,
            text width=3.3cm,
            minimum height=0.65cm,
            inner sep=5pt
        },
        method name/.style={
            align=center,
            text width=3.5cm,
            font=\small\bfseries,
            anchor=north
        },
        arrow/.style={
            -{Stealth[length=2mm]},
            thick,
            draw=black!70
        }
    ]

    \node[input, align=center] (i1) at (0, 0) {
    \textbf{Query}\\
    Image + question\\[4pt]
    {\color{black!25}\rule{2.6cm}{0.4pt}}\\[4pt]
    {\color{red}\(\boldsymbol{\times}\)}
    \textbf{No demonstrations}
    };

    \node[demo, align=center] (i2) at (4.2, 0) {
    \textbf{Query}\\
    Image + question\\[1pt]
    {\color{black!25}\rule{2.6cm}{0.4pt}}\\[4pt]
    {\color{green!60!black}\(\checkmark\)} \textbf{Demonstrations}\\
    Image + question + answer\\
    {\color{red}\(\times\)} \textbf{No reasoning traces}
    };

\node[rationale, align=center] (i3) at (8.4, 0) {
    \textbf{Query}\\
    Image + question\\[4pt]
    {\color{black!25}\rule{2.6cm}{0.4pt}}\\[4pt]
    {\color{green!60!black}\(\checkmark\)} \textbf{Demonstrations}\\
    Image + question + answer +\\
    {\color{green!60!black}\(\checkmark\)}
    \textcolor{orange!70!black}{\textbf{Reasoning traces}}
};

    \node[model, above=1.71cm of i1] (m1) {VLM};
    \node[model, above=0.65cm of i2] (m2) {VLM};
    \node[model, above=0.57cm of i3] (m3) {VLM};

    \node[answer, above=0.65cm of m1] (a1) {Predicted answer};
    \node[answer, above=0.65cm of m2] (a2) {Predicted answer};
    \node[answer, above=0.65cm of m3] (a3) {Predicted answer};

    \node[method name] at (0, -0.3) {Direct prompting};
    \node[method name] at (4.2, -0.3) {Vanilla MM-ICL};
    \node[method name] at (8.4, -0.3) {\method (Ours)};

    \draw[arrow] (i1.north) -- (m1.south);
    \draw[arrow] (m1.north) -- (a1.south);

    \draw[arrow] (i2.north) -- (m2.south);
    \draw[arrow] (m2.north) -- (a2.south);

    \draw[arrow] (i3.north) -- (m3.south);
    \draw[arrow] (m3.north) -- (a3.south);

    \end{tikzpicture}%
    }
    \caption{
        \textbf{Three approaches to spatial reasoning in VLMs}. Direct prompting
        uses the query alone. Vanilla MM-ICL adds demonstrations containing
        image-question-answer examples, while \method augments them with
        structured reasoning traces (or \textbf{rationales}).
    }
    \label{fig:teaser}
\end{figure}
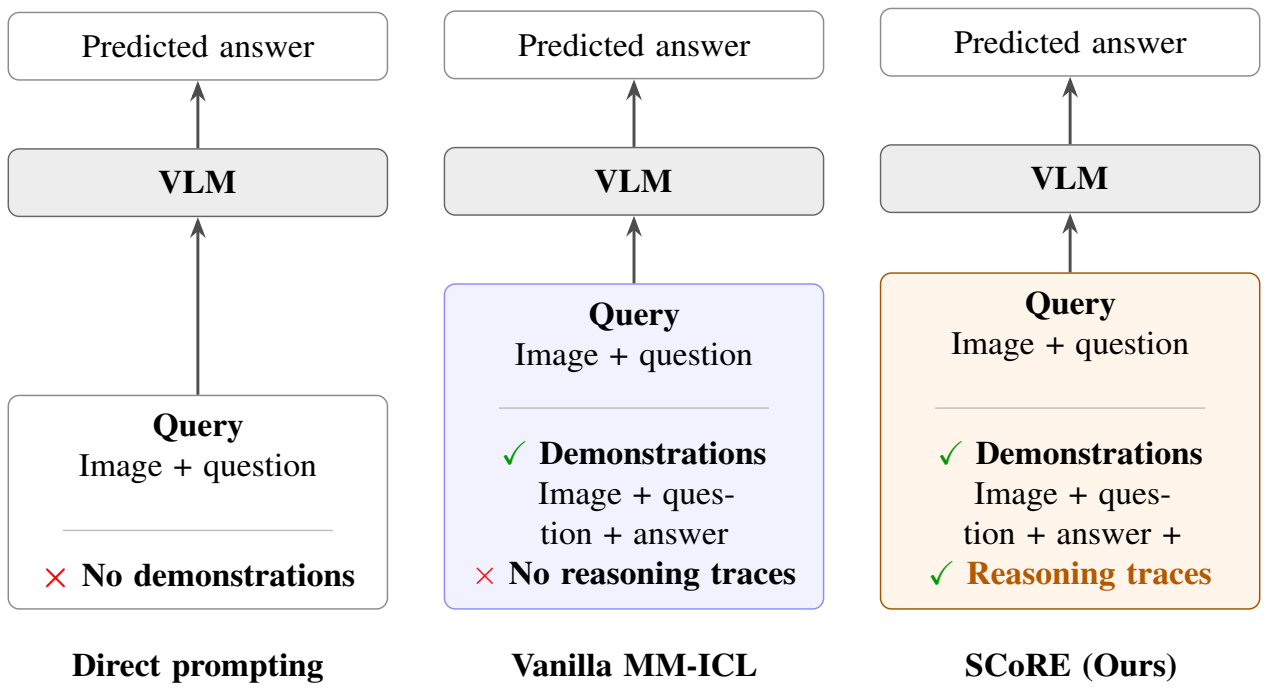
Multimodal in-context learning (MM-ICL) has been shown to be effective for image understanding \cite{qin2024factors,doveh2024multimodalicl,garosi2026circle} and generation \cite{sun2024generative}. However, extending MM-ICL for improving spatial reasoning presents two unique challenges. First, MM-ICL methods retrieve demonstrations using contrastive embeddings~\cite{qin2024factors} that capture global semantic information. Consequently, scenes containing the same objects but arranged in different spatial configurations may appear similar~\cite{thrush2022winoground}, leading to demonstrations with incorrect spatial relationships being retrieved. Second, spatial reasoning involves a sequence of interdependent steps, meaning that an incorrect premise in a demonstration can propagate errors throughout the subsequent reasoning process. Such noisy demonstrations can undermine the effectiveness of ICL~\cite{gao2024noiserobustness}. Furthermore, including images as demonstration in the prompt may additionally introduce visual interference and distract the model from the query~\cite{doveh2024multimodalicl}.

In this work, we investigate the following research question: ``\textit{How can MM-ICL improve spatial reasoning, if at all?}" In particular, we use synthetic in-context demonstrations because they provide controllable scenes with explicitly defined spatial relationships and automatically available annotations, both of which are essential for spatial reasoning. Our preliminary experiments using four open-source VLMs at the 4B-7B scale show that vanilla MM-ICL provides no tangible benefit over direct prompting. Instead, models often collapse, hallucinate, or confuse a context image with the target image, particularly as the number of demonstrations increases. These findings suggest that, without careful design, MM-ICL is indeed a \textit{miss} for improving spatial reasoning.

Our analysis suggests that the limited effectiveness of MM-ICL stems not from the lack of photorealism in synthetic demonstrations, but from the difficulty open-source VLMs face in performing the complex reasoning required by spatial tasks. To address this limitation, we propose \textbf{\method} (\textbf{S}patial \textbf{Co}nsensus-based \textbf{R}ationale \textbf{E}xtraction), a training-free framework that augments synthetic in-context demonstrations with reasoning traces, which we call \emph{rationales}, as shown in Fig. \ref{fig:teaser}. These demonstrations are sourced from procedural data generators such as QuickDraw~\cite{ha2017quickdraw} and Blender~\cite{pang2025forg3d}. \method curates reliable, spatially grounded rationales by leveraging the relationship between the questions and answers in demonstration samples. It also selects demonstrations based on textual rather than visual similarity. Rationale generation can be performed offline, without adding generation costs at inference time relative to direct prompting and vanilla MM-ICL.

We evaluate \method on multiple-choice spatial reasoning tasks using two real-world benchmarks, \textbf{EmbSpatial-Bench}~\cite{du2024embspatial} and \textbf{SpatialMQA}~\cite{liu2025spatialmqa}, and four synthetic in-context datasets comprising 1,179 demonstrations. Overall, \method outperforms direct prompting and vanilla MM-ICL baselines in seven of the eight settings. Extensive ablations over context modality, context source, number of demonstrations, and sampling budget reveal that these gains are conditional: they are concentrated among weaker zero-shot reasoners, do not scale with the number of demonstrations, and do not necessarily require images in the demonstrations. These findings provide novel insights into the conditions under which MM-ICL improves spatial reasoning.

In summary, we make three \textbf{contributions}: \textbf{(i)} We investigate the effectiveness of MM-ICL for spatial reasoning in open-weight VLMs with 4-7B parameters, examining why in vanilla form it can be a \textit{miss} and under what conditions it can be a \textit{hit}. \textbf{(ii)} We develop a reproducible pipeline for generating synthetic in-context demonstrations, reducing the need for costly manual collection and curation. \textbf{(iii)} We propose \method, a training-free framework that refines in-context demonstrations through the generation and curation of spatially grounded rationales to improve spatial reasoning.
\section{Related Work}
\label{sec:related}
\paragraph{{Synthetic data and spatial reasoning in VLMs}}
Despite recent progress, VLMs continue to struggle with spatial relations, object localization, and viewpoint-dependent reasoning, as highlighted by benchmarks such as What's Up, CLEVR, and InternSpatial~\cite{kamath2023whatsup,johnson2017clevr,internspatial2025}.  Recent work has surveyed this landscape, organizing spatial reasoning tasks, benchmarks, and improvement methods into training-based and inference-based approaches~\cite{liu2025spatialreasoningmultimodallarge}. Synthetic data has emerged as an important direction for addressing these limitations, building on its established use across computer vision tasks, including object detection and tracking~\cite{detection_tracking}, material recognition~\cite{material_classification}, 3D reconstruction~\cite{3d_reconstruction}, surface defect detection~\cite{defect_detection} and inverse rendering~\cite{inverse_rendering}. Works such as SpaRE generate large-scale spatial question-answering data to improve spatial understanding through model training~\cite{spare}, while ViLaSR uses synthetic supervision to teach VLMs visual reasoning through drawing-based operations~\cite{vilasr}. Other approaches improve spatial capabilities through reference-frame-aware robotic data~\cite{song2025robospatial}, geometry-grounded architectures~\cite{hu2025g2vlm}, region-aware pretraining~\cite{chen2025cloc}, and attention re-balancing~\cite{chen2025adaptvis}. In contrast to these training-oriented approaches, \method investigates synthetic spatial tasks as a source of reusable in-context demonstrations, enabling spatial reasoning to be improved at inference time without updating the underlying VLM parameters.
\paragraph{Multimodal ICL and retrieval.}
Few-shot adaptation~\cite{alayrac2022flamingo,doveh2024multimodalicl} and retrieval augmentation~\cite{lewis2020retrieval,yasunaga2023ragmultimodal} usually select demonstrations by embedding similarity.
Multimodal ICL has been found to rely mostly on the text of the demonstrations~\cite{baldassini2024what,zhao2024svat}, and imperfect context harms generative models, which CIRCLE counters by iteratively refining the pseudo-labels of in-context examples for classification~\cite{garosi2026circle}.
We address the analogous problem for spatial reasoning, where a demonstration is a rationale rather than a class label. 

\begin{figure*}[t]
\centering
\setlength{\tabcolsep}{0pt}
\begin{tabular}{@{}c@{\hspace{0.07in}}c@{\hspace{0.07in}}c@{\hspace{0.07in}}c@{\hspace{0.07in}}c@{\hspace{0.07in}}c@{}}
\multicolumn{4}{c}{%
  $\overbrace{\hspace{4.0in}}^{\text{Source dataset (in-context demonstrations)}}$
} &
\multicolumn{2}{c}{%
  $\overbrace{\hspace{2.6in}}^{\text{Target datasets (queries)}}$
}\\[3pt]
\includegraphics[height=0.98in]{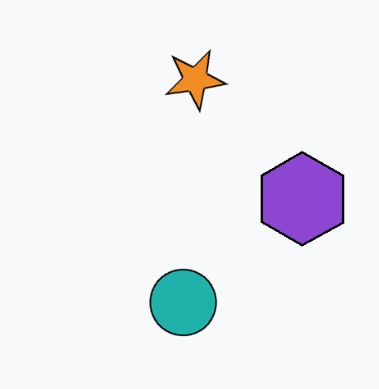} &
\includegraphics[height=0.98in]{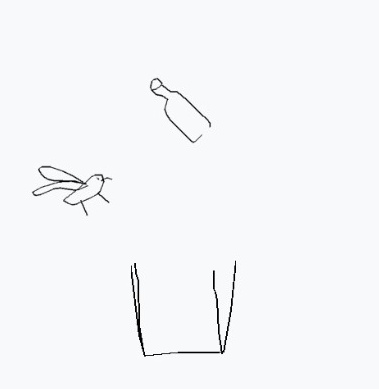} &
\includegraphics[height=0.98in]{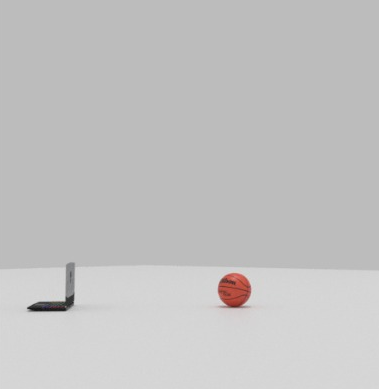} &
\includegraphics[height=0.98in]{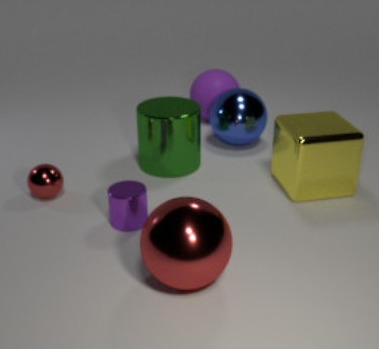} &
\includegraphics[height=0.98in]{figs/ex/ex_embspatial.jpg} &
\includegraphics[height=0.98in]{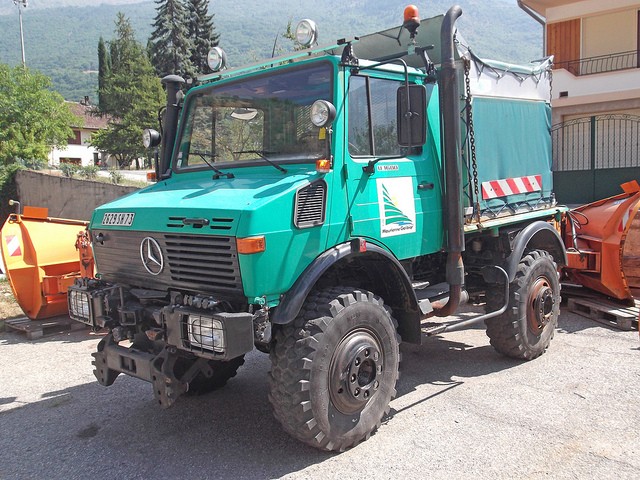}\\[3pt]
\parbox[t]{0.96in}{\footnotesize\raggedright\textbf{Primitive}: ``What color is the circle?''} &
\parbox[t]{0.96in}{\footnotesize\raggedright
\textbf{QuickDraw}: ``How many objects?''} &
\parbox[t]{0.96in}{\footnotesize\raggedright
\textbf{Blender}: ``Where is the laptop relative to the basketball?''} &
\parbox[t]{1.06in}{\footnotesize\raggedright
\textbf{CLEVR}: ``Shape of the red metallic thing left of the large red ball?''} &
\parbox[t]{1.28in}{\footnotesize\raggedright
\textbf{EmbSpatial-Bench}~\cite{du2024embspatial}: ``What is the spatial configuration between microwave and book?''} &
\parbox[t]{1.28in}{\footnotesize\raggedright
\textbf{SpatialMQA}~\cite{liu2025spatialmqa}: ``If you were sitting in the driver's seat of the green vehicle, where would the black iron door be relative to you?''} \\[3pt]
\parbox[t]{0.96in}{\footnotesize\raggedright
(A) red, (B) teal, (C) blue, (D) yellow
\par Answer: B} &

\parbox[t]{0.96in}{\footnotesize\raggedright
(A) 2, (B) 3, (C) 4, (D) 5
\par Answer: B} &

\parbox[t]{0.96in}{\footnotesize\raggedright
(A) left, (B) right, (C) above, (D) below
\par Answer: A} &

\parbox[t]{1.06in}{\footnotesize\raggedright
(A) cube, (B) cylinder, (C) sphere, (D) cone
\par Answer: C} &

\parbox[t]{1.28in}{\footnotesize\raggedright
(A) above, (B) below, (C) left, (D) right
\par Answer: A} &

\parbox[t]{1.28in}{\footnotesize\raggedright
(A) in front, (B) behind, (C) left, (D) right
\par Answer: B}
\end{tabular}
\caption{\textbf{Examples of source demonstrations and target queries.} The four synthetic datasets on the left provide in-context demonstrations, while the two real-image benchmarks on the right provide target queries. Each example is a MCQ with one correct answer.}
\label{fig:examples}
\end{figure*}

\paragraph{Reasoning traces and self-consistency.}
Chain-of-thought (CoT) prompting~\cite{wei2022chain} encourages language models to generate intermediate reasoning steps before producing an answer. However, these reasoning traces can contain errors that propagate to the final prediction~\cite{gao2024noiserobustness}. Self-consistency~\cite{wang2022selfconsistency} addresses this issue by sampling multiple reasoning paths and aggregating their final answers through majority voting. Building on this principle, \method generates multiple reasoning trajectories offline for each candidate demonstration and identifies a set of consistent trajectories. It then uses a spatial-grounding score to select a rationale that explicitly describes locations and spatial relationships.

\section{Methodology}
\label{sec:method}

In this section, we first introduce the preliminaries and problem setup for multimodal in-context learning (Sec.~\ref{sec:prelim}). We then describe the construction of our synthetic in-context dataset (Sec.~\ref{sec:context-construction}). Finally, we present our proposed method, \method, in Sec.~\ref{sec:score}.

\subsection{Preliminary and problem setup}
\label{sec:prelim}
Multimodal in-context learning (MM-ICL) conditions a VLM on a set of input-output demonstrations to guide its prediction for a query, without updating the model parameters. Following \cite{qin2024factors}, we formally describe the construction of a multimodal in-context demonstration dataset $\mathcal{V}_n = \{x_1, x_2, \cdots, x_n\}$, containing $n$ multimodal samples or tuples $x_i = (x^\text{vis}_i, x^\text{txt}_i, O_i)$, where $x^\text{vis}_i$ denotes the visual input, $x^\text{txt}_i$ the textual input (or question), and $O_i$ the answer options (e.g., MCQ options), with $y_i \in O_i$ being the correct option or ground-truth. At test time, given a target query $q$, the task in MM-ICL is to identify a subset of relevant demonstrations from $\mathcal{V}_n$ through a given retrieval technique.

\subsection{Construction of synthetic in-context dataset}
\label{sec:context-construction}
In this work, we draw in-context demonstrations from four synthetic sources, namely Primitive, QuickDraw~\cite{ha2017quickdraw}, Blender \cite{pang2025forg3d}, and CLEVR~\cite{johnson2017clevr}. We choose synthetic demonstrations not only because they are easy to generate on demand, but also because their images come from a different domain than the query images. This domain gap reduces the risk of information leakage through visual resemblance, while requiring the model to benefit from demonstrations of \textit{how} to solve a spatial question. In Fig. \ref{fig:examples} we show a few examples of in-context demonstrations and queries.

Concretely, for each multimodal sample $x_i$ used as an in-context demonstration, we introduce two additional elements: a question type $t_i$ and a set of tags $T_i$. Intuitively, the question types provide a coarse-grained categorization of spatial reasoning tasks for grouping and analysis, whereas tags capture more fine-grained semantic and logical characteristics of individual questions. Thus, question types are used exclusively for dataset analysis, whereas tags serve as the basis for retrieving relevant demonstrations.

In detail, the question type $t_i$ describes the spatial relationship or reasoning task represented by the demonstration. For example, ``relative position" type concerns the position of one object from the perspective of the other, whereas ``same relate" type requires identifying a target object that shares an attribute, such as material, with another object. 

The tag set $T_i$ consists of LLM-generated tags assigned to each sample $x_i$ based on its question $x^\text{txt}_i$ and answer options $O_i$. Tags such as ``relative position", ``negation logic", ``boolean logic" characterize the type of reasoning required to relate the question to its answer. They are used to retrieve relevant in-context demonstration.

Each sample in the synthetic in-context dataset is thus represented as $\tilde{x}_i = (x^\text{vis}_i, x^\text{txt}_i, O_i, t_i, T_i)$. Throughout this paper, we refer to the synthetic dataset as the \textit{source dataset}. Details on generation of question types and tag sets, along with further qualitative examples, are provided in Sec. \ref{sec:app_dataset}.

\begin{figure}[t]
\centering
\scalebox{0.85}{%
\begin{minipage}{\linewidth}
\begin{tcolorbox}[
    colback=blue!4,
    colframe=blue!40!black,
    boxrule=0.5pt,
    arc=2mm,
    left=2mm,
    right=2mm,
    top=2mm,
    bottom=2mm
]
\begin{minipage}[t]{0.24\linewidth}
\vspace{0pt}
\includegraphics[width=\linewidth]{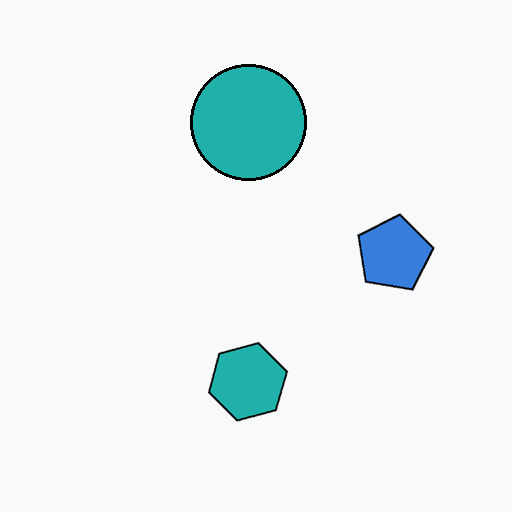}
\end{minipage}\hfill
\begin{minipage}[t]{0.73\linewidth}
\vspace{0pt}
\textbf{Question.} What is the spatial relationship of the hexagon in relation to your point of view within the image?

\vspace{3pt}
A) above \quad B) left of \quad C) center\quad \\\textbf{D) below}
\end{minipage}
\end{tcolorbox}
\begin{tcolorbox}[
    enhanced,
    frame hidden,
    borderline west={2pt}{0pt}{red!60!black},
    colback=red!4,
    sharp corners,
    left=3mm, right=2mm, top=1.5mm, bottom=1.5mm
]
\textbf{Rationale from prompt ``Reason step by step''}
\smallskip
The image shows three hexagons, one large and two smaller ones. The large hexagon is positioned above the two smaller ones. The point of view is located below the large hexagon, so the spatial relationship of the hexagon in relation to the point of view is that it is above the point of view.
\smallskip
\textcolor{red!60!black}{\textbf{Answer: A) The hexagon is above the point of view.}}
\end{tcolorbox}
\begin{tcolorbox}[
    enhanced,
    frame hidden,
    borderline west={2pt}{0pt}{green!45!black},
    colback=green!4,
    sharp corners,
    left=3mm, right=2mm, top=1.5mm, bottom=1.5mm
]
\textbf{Rationale extracted by \method}
\smallskip
Step 1 (Spatial Grounding): The hexagon is located at the bottom of the image, relative to the viewer's perspective.\\
Step 2 (Spatial Projection): The hexagon is positioned lower than the viewer's perspective, as it is not at the top of the image.\\
Step 3 (Deduction): Given the hexagon's position at the bottom, it is below the point of view.\\
\smallskip
\textcolor{green!45!black}{\textbf{Answer: D) The hexagon is below the point of view.}}
\end{tcolorbox}
\end{minipage}%
}
\caption{\textbf{Examples of two generated rationales}. \textbf{Top}: using a generic prompt ``Reason step by step". \textbf{Bottom}: using \method.
}
\label{fig:spatial-rationale}
\end{figure}

\subsection{Spatial Consensus-based Rationale Extraction}
\label{sec:score}

The core idea of \method is to augment multimodal in-context demonstrations \(\tilde{x}_i\), which contain question–answer pairs, with \textit{worked-out examples} that provide explicit \textit{rationales} (or reasoning trace) for solving spatial questions. The resulting worked-out demonstration therefore comprises the original image, question, answer options, rationale, and answer. We hypothesize that effective spatial reasoning requires a structured sequence of reasoning steps, whereas simply prompting a model to ``reason step by step'' does not ensure that it produces a correct or informative reasoning trace. \method addresses this limitation by providing structured rationales for $\tilde{x}_i$ that guide the model through the steps needed to answer a query \(q\). Fig.~\ref{fig:spatial-rationale} illustrates the difference between the two types of reasoning trace.

Concretely, \method comprises \textbf{rationale extraction} (Sec. \ref{sec:rationale_extraction}), followed by its \textbf{refinement} (Sec. \ref{sec:rationale-refinement}) and \textbf{scoring} mechanism for constructing a reliable pool of demonstrations (Sec. \ref{sec:score-grounding}). Finally, it \textbf{retrieves} (Sec. \ref{sec:retrieval}) most reliable and relevant demonstrations given a query. We enumerate different variations of \method in Sec. \ref{sec:prompting-parsing}. We report the overview of \method and its algorithm in Sec. \ref{sec:app_impl}.

\subsubsection{Rationale extraction}
\label{sec:rationale_extraction}
This step defines a standard \emph{template} for extracting rationales for samples in $\mathcal{V}_n$. Formally, given an in-context demonstration $\tilde{x}_i$, the template is constructed by following three simple steps:
(i) \emph{Spatial grounding} localizes the objects named in the question $x^\text{txt}_i$ with boxes $[h_{\min},w_{\min},h_{\max},w_{\max}]$ on a $0$--$1000$ scale whose origin is the top-left corner, or by relative position when coordinates cannot be estimated; (ii) \emph{Spatial projection} analyzes the relations among them: depth, overlap and occlusion, relative orientation, and changes of reference frame, and
(iii) \emph{Deduction} derives the correct option strictly from the evidence of the first two steps, and a final line states the answer in a fixed format.
Unlike an instruction that can only state this template in words, a worked-out demonstration provides richer information to the model, as shown in Fig. \ref{fig:spatial-rationale}. Note that the rationales are built offline and are reused by every query. We refer the reader to Sec. \ref{sec:app_rationale} for details regarding rationale extraction and more qualitative examples from each in-context dataset.

\subsubsection{Rationale refinement}
\label{sec:rationale-refinement}

Not all rationales are informative, and thus requires a refinement procedure. Formally, for each context sample, the evaluated VLM $f_\theta$ generates $K$ trajectories,
\begin{equation}
  \{(r_k,\hat y_k)\}_{k=1}^{K}\sim f_\theta\big(P(i);\tau\big),
  \label{eq:sample}
\end{equation}
where $P(i)$ is the prompt described in Sec. \ref{sec:rationale_extraction}, $\tau$ is sampling temperature, $r_k$ is the reasoning trace and $\hat y_k\in\mathcal O$ is the answer option selected in the $k-$th trajectory. We omit the sample index for brevity.

We consider two policies for selecting candidate trajectories. The first, \emph{supervised guidance} (SG), retains trajectories whose predicted answer matches the ground-truth option $y$. Its agreement ratio is defined as
\begin{equation}
  \alpha=\frac{|\{k \mid \hat y_k=y\}|}{K}.
  \label{eq:sg}
\end{equation}
The second, \emph{autonomous consensus} (AC), operates without ground-truth labels and retains trajectories whose predicted answer matches the plurality answer~\cite{wang2022selfconsistency},
\begin{equation}
\begin{aligned}
  y^{*}&=\argmax_{a\in\mathcal O}\sum_{k=1}^{K}\mathbb I(\hat y_k=a),\\
  \gamma&=\frac1K\sum_{k=1}^{K}\mathbb I(\hat y_k=y^{*}).
\end{aligned}
  \label{eq:ac}
\end{equation}
Both policies select from the same \(K\) trajectories, allowing us to compare selection based on the SG with AC.

\subsubsection{Scoring rationales}
\label{sec:score-grounding}
To construct a reliable pool of demonstrations, we select spatially grounded rationales and prioritize samples whose generated answers show sufficient agreement. Among the candidates, the rationale $r^*$ is the one that maximizes a spatial-grounding score $S(r)$. The score rewards geometrically valid bounding boxes, the use of spatial terms, and the presence of all three reasoning steps described in Sec. \ref{sec:rationale_extraction}, while penalizing rationales that are too short, too long, or repetitive. It thus favors rationales that explicitly describe locations and spatial relationships, but does not verify whether those descriptions are correct. The full definition of $S(r)$ is provided in Sec. A. A sample is marked \emph{stable} ($s_i{=}1$) when its agreement ratio ($\alpha_i$ or $\gamma_i$) reaches a threshold $\theta$ and $S(r^*)$ reaches a minimum $S_{\min}$. Stable samples form the set $\mathcal{S}_\text{stable} = \{i \mid s_i = 1\}$, while the remaining samples form the fallback set $\mathcal{S}_\text{fallback}$.

\subsubsection{Demonstration retrieval}
\label{sec:retrieval}
The goal of this step is to select reliable and relevant demonstrations that provide diverse examples for answering the query. Given a query $q$, we rank the samples within each of the sets $\mathcal{S}_\text{stable}$ and $\mathcal{S}_\text{fallback}$ described in Sec. \ref{sec:score-grounding} according to their similarity to $q$. This ensures a consistent representation of reasoning characteristics across queries and candidate demonstrations. We consider three similarity measures: the Jaccard similarity between tag sets
\begin{equation}
  J\big(T(q),T(m)\big)=\frac{|T(q)\cap T(m)|}{|T(q)\cup T(m)|},
  \label{eq:jaccard}
\end{equation}
the cosine similarity between BGE question embeddings~\cite{xiao2024bge}, and the cosine similarity between SigLIP image embeddings~\cite{zhai2023siglip}, each capturing complementary aspects of demonstration relevance. For each similarity-based strategy, we select $N$ demonstrations from $\mathcal{S}_\text{stable}$, drawing from $\mathcal{S}_\text{fallback}$ only when necessary. As a reference, we also consider a fourth strategy that samples demonstrations uniformly at random from the entire pool.

\subsubsection{Prompting and parsing in \method} 
\label{sec:prompting-parsing}
The prompt concatenates the instructions, the $N$ demonstrations, and the query.
Demonstrations are either \emph{text-only} (question, options, rationale, answer) or \emph{multimodal} (the same, preceded by the image); the image of the query is always present.
The same prompt skeleton yields the baselines of \cref{sec:setup}: removing the rationales gives plain in-context learning, and removing the demonstrations gives zero-shot prompting, each with or without the request to reason on the query.
Outputs are mapped to option keys by a deterministic four-tier parser $\mathcal E(\cdot)$ (explicit key, explicit option text, trailing-line key, trailing-line substring).
An output that matches no tier, that reaches the generation limit, or whose prompt exceeds the context window counts as \textsc{unknown} and is scored as an error.

\section{Experiments}
\label{sec:exp}

\subsection{Experimental setup}
\label{sec:setup}

\noindent\textbf{Evaluation benchmarks}. Following prior works, we evaluate methods on two real-world benchmarks: EmbSpatial-Bench~\cite{du2024embspatial} and SpatialMQA~\cite{liu2025spatialmqa} that support MCQ-type questions. In detail, EmbSpatial-Bench contains 3640 four-option questions over indoor scenes rendered from embodied 3D environments and asks for one of six egocentric relations (above, under, left, right, close, far). SpatialMQA~\cite{liu2025spatialmqa} contains 5392 human-annotated questions over COCO photographs with two, four, or six options; most of them require the model to take the viewpoint of an entity in the image rather than that of the camera. We report model performance on their test sets, totalling 1119 questions for EmbSpatial-Bench and 1076 for SpatialMQA. 

\vspace{1mm}
\noindent\textbf{In-context datasets}. The synthetic source datasets consist of in-context demonstrations that vary in scene complexity and photorealism and test different aspects of spatial reasoning. The four datasets are: Primitive that contains 2D planar shapes, QuickDraw contains 2D hand-drawn sketches, CLEVR contains 3D shapes that are well-suited for multi-hop diagnostic tasks, and Blender contains images rendered from 3D scenes supporting translational and reflectional reference frames. The four source datasets amass to 1179 demonstrations, which are used one at a time and as their union (\emph{All}). 

\vspace{1mm}
\noindent\textbf{Models}. We evaluated four open-source instruction-tuned VLMs on the 4-7B parameters scale: LLaVA-1.6-Mistral~\cite{liu2024llavanext}, Qwen2-VL~\cite{wang2024qwen2vl}, Qwen2.5-VL~\cite{bai2025qwen25vl}, and Phi-3.5-Vision~\cite{abdin2024phi3}.
They differ mainly in visual encoding (tiled sub-patches for LLaVA, native dynamic resolution for the Qwen models, multi-crop for Phi). Note that we did not evaluate any frontier models, such as GPT-6 or Gemini-4 family of models, as our goal is to improve the spatial reasoning of ``non-reasoning" models, as opposed to powerful frontier models that perhaps are already strong in reasoning.

\vspace{1mm}
\noindent\textbf{Baselines}. We compare our \method with four baselines. The Zero-Shot (ZS) prompting baseline that uses no demonstrations (or ICL) and asks either for the option letter alone or for three-step reasoning before the answer (ZS-R). Contrarily, Multimodal in-context learning baseline (for simplicity abbreviated as ICL) allows $N$ demonstrations composed of question, options, and answer, again with a direct (ICL) or a reasoning (ICL-R) request on the query.
\method shows the same demonstrations together with their refined rationale and always asks for reasoning.
ICL-R is therefore the closest control: it differs from \method only in the absence of the rationales. 

\vspace{1mm}
\noindent\textbf{Protocol}. The grid covers $N\in\{1,4,8\}$ demonstrations, text-only or multimodal demonstrations, four retrieval variants, and five context sources, which gives 120 configurations each for ICL and ICL-R; \method adds the policy (SG or AC) and $K\in\{1,4,8,16\}$ trajectories, for 960 configurations.
Counting the zero-shot runs, the study comprises 9{,}616 evaluation runs.
Trajectories are sampled at $\tau{=}0.5$ and a context task is stable with $\theta{=}0.5$ (simple majority); a rationale is accepted as grounded with $S_{\min}{=}0.3$.
All answers are decoded greedily with a limit of 2{,}048 new tokens, so each configuration is a single deterministic run. 

\vspace{1mm}
\noindent\textbf{Metrics and their reading}. Accuracy is the share of correct answers over \emph{all} test questions, so an \textsc{unknown} output counts as an error; chance level, the mean of one over the number of options, is $25.0\%$ on EmbSpatial-Bench and $27.1\%$ on SpatialMQA.
For each method two statistics are reported.
\textbf{Peak} is the accuracy of its best configuration and \textbf{Mean} the average over all its configurations.
The two answer different questions: Peak tells what a method can reach when it is tuned, Mean what it delivers when it is not.
With about 1{,}100 questions the $95\%$ binomial interval is close to $\pm2.9$ points on both benchmarks, and smaller differences are treated as ties throughout.

Further details regarding experimental setup are provided in Sec. \ref{sec:app_impl} and \ref{sec:app_dataset}.

\begin{table*}[t]
\centering
\footnotesize
\setlength{\tabcolsep}{4pt}
\providecolor{scorebg}{gray}{0.90}
\begin{adjustbox}{max width=\linewidth}
\scalebox{0.8}{
\begin{tabular}{@{}ll cccc>{\columncolor{scorebg}}c>{\columncolor{scorebg}}c cccc>{\columncolor{scorebg}}c>{\columncolor{scorebg}}c@{}}
\toprule
 & & \multicolumn{6}{c}{EmbSpatial} & \multicolumn{6}{c}{SpatialMQA} \\
\cmidrule(lr){3-8}\cmidrule(lr){9-14}
 & & \multicolumn{2}{c}{Zero-shot} & \multicolumn{2}{c}{ICL} & \multicolumn{2}{>{\columncolor{scorebg}}c}{SCoRE} & \multicolumn{2}{c}{Zero-shot} & \multicolumn{2}{c}{ICL} & \multicolumn{2}{>{\columncolor{scorebg}}c}{SCoRE} \\
\cmidrule(lr){3-4}\cmidrule(lr){5-6}\cmidrule(lr){7-8}\cmidrule(lr){9-10}\cmidrule(lr){11-12}\cmidrule(lr){13-14}
 & Model & Dir. & Reas. & Dir. & Reas. & AC & SG & Dir. & Reas. & Dir. & Reas. & AC & SG \\
\midrule
\multirow{4}{*}{\rotatebox{90}{Peak}} & Qwen2-VL & 60.7 & 60.4 & 62.1 & 59.8 & \textbf{64.0} & 62.2 & 31.0 & 32.4 & 32.6 & 36.3 & \textbf{38.1} & 37.8 \\
 & Qwen2.5-VL & 67.2 & 62.2 & \textbf{69.2} & 66.8 & 67.3 & 67.3 & 35.9 & 37.7 & 37.3 & 40.1 & 40.0 & \textbf{40.3} \\
 & LLaVA-1.6 & 40.8 & 41.5 & 45.9 & 43.2 & 58.8 & \textbf{59.0} & 32.4 & 25.7 & 30.7 & 28.8 & 33.2 & \textbf{33.4} \\
 & Phi-3.5-V & 53.6 & 52.9 & 53.5 & 54.1 & \textbf{55.9} & 54.9 & 30.9 & 31.8 & 31.6 & 34.0 & 35.1 & \textbf{35.5} \\
\midrule
\multirow{4}{*}{\rotatebox{90}{Mean}} & Qwen2-VL &  &  & \textbf{58.9} & 45.1 & 56.6 & 56.5 &  &  & 30.2 & \textbf{33.2} & 32.6 & 32.7 \\
 & Qwen2.5-VL &  &  & \textbf{66.6} & 63.4 & 63.2 & 63.2 &  &  & 35.4 & \textbf{37.3} & 36.2 & 36.3 \\
 & LLaVA-1.6 &  &  & 40.9 & 30.4 & 48.2 & \textbf{48.7} &  &  & \textbf{29.3} & 25.2 & 27.4 & 27.5 \\
 & Phi-3.5-V &  &  & 50.1 & \textbf{50.3} & 49.7 & 49.5 &  &  & 28.9 & \textbf{31.0} & 30.6 & 30.8 \\
\bottomrule
\end{tabular}}
\end{adjustbox}
\caption{\textbf{Accuracy (\%) of SCoRE and baselines.} Peak: best configuration of each method (context source, shots, images, retrieval and, for SCoRE, $K$); Mean: average over the same configurations (zero-shot has a single configuration). AC: majority-vote rationale selection (no ground truth); SG: ground-truth-guided selection. SCoRE shaded; best per row and dataset in bold. Chance: EmbSpatial 25.0, SpatialMQA 27.1.}
\label{tab:main}
\end{table*}

\subsection{Main results}
\label{sec:main}

In \cref{tab:main} we compare \method with different baselines, where we observe that asking a model to reason does not automatically bring improvements.
Without demonstrations, the reasoning request leaves three models within one point of direct answering on EmbSpatial-Bench and costs Qwen2.5-VL $5.0$ points; on SpatialMQA it adds between $0.9$ and $1.8$ points for three models and costs LLaVA $6.7$.
Reasoning thus becomes useful only if the prompt also shows the model what a good reasoning chain looks like, and the two in-context variants differ precisely in how they try to do so.

At its best configuration, \method is the most accurate method in seven of the eight (model, benchmark) pairs, the exception being Qwen2.5-VL on EmbSpatial-Bench, where direct ICL reaches $69.2\%$.
The size of the advantage, however, depends strongly on the model.
For LLaVA on EmbSpatial-Bench, \method reaches $59.0\%$ against $41.5\%$ for zero-shot reasoning and $45.9\%$ for the best baseline, a gain of $13.1$ points that no other method approaches.
In the other six pairs where it leads, the margin over the best baseline lies between $0.2$ and $1.9$ points, inside the statistical uncertainty.
The comparison with zero-shot reasoning is more favorable, from $+2.6$ to $+7.7$ points in the other seven pairs, which indicates that worked examples do repair part of what the bare reasoning request breaks.
The label of the context task adds nothing measurable: SG and AC peak within $1.8$ points of each other everywhere and their means within $0.5$, so the label-free policy can be used without loss.

\vspace{1mm}
\noindent\textbf{The gains must be calibrated}. The Mean rows of \cref{tab:main} qualify this picture.
The distance between the best and the average \method configuration ranges from $4.0$ to $10.6$ points, and the average configuration falls below zero-shot reasoning in four of the eight pairs.
The share of \method configurations that beat zero-shot reasoning makes the dependence explicit: it is $84.0\%$ for LLaVA and $76.5\%$ for Qwen2.5-VL on EmbSpatial-Bench, but $2.8\%$ for Qwen2-VL and $4.0\%$ for Phi on the same benchmark, and between $11.4\%$ and $73.3\%$ on SpatialMQA.
Nor is there a setting that transfers: the eight best configurations use five different context sources, values of $K$ from $1$ to $8$, both policies and both modalities; their only regularities are a single demonstration in six cases and tag-based retrieval in six.
\method should therefore be read as a method that pays off when it is calibrated for the model and the benchmark at hand, and not as a recipe that improves accuracy by default.

\begin{table}[t]
\centering
\footnotesize
\setlength{\tabcolsep}{3.4pt}
\providecolor{scorebg}{gray}{0.90}
\begin{adjustbox}{max width=\linewidth}
\begin{tabular}{@{}l cc>{\columncolor{scorebg}}c cc>{\columncolor{scorebg}}c@{}}
\toprule
 & \multicolumn{3}{c}{EmbSpatial} & \multicolumn{3}{c}{SpatialMQA} \\
\cmidrule(lr){2-4}\cmidrule(lr){5-7}
Model & ICL & ICL-R & SCoRE & ICL & ICL-R & SCoRE \\
\midrule
Qwen2-VL & \textbf{0.0} & 19.3 & \textbf{0.0} & \textbf{0.0} & 4.3 & 0.4 \\
Qwen2.5-VL & \textbf{0.0} & 0.2 & 0.1 & \textbf{0.0} & 0.2 & 0.3 \\
LLaVA-1.6 & \textbf{3.4} & 31.8 & 6.3 & \textbf{0.3} & 13.9 & 8.6 \\
Phi-3.5-V & \textbf{0.0} & 0.5 & 0.5 & \textbf{0.0} & 0.1 & 1.0 \\
\bottomrule
\end{tabular}
\end{adjustbox}
\caption{\textbf{UNKNOWN rate (\%).} Mean over configurations of the share of unparsable, truncated or rejected answers. SCoRE shaded; lowest per row and dataset in bold.}
\label{tab:unknown}
\end{table}

\vspace{1mm}
\noindent\textbf{Reasoning in context without losing stability.}
What \method offers in exchange is robustness of the reasoning regime.
ICL-R asks the model to reason while showing it demonstrations that contain only answers, and for two models this mismatch is destructive on EmbSpatial-Bench: the Mean of ICL-R drops to $45.1\%$ for Qwen2-VL and $30.4\%$ for LLaVA, $14.7$ and $12.8$ points below its own Peak, with a standard deviation across configurations of $10.0$ and $8.8$ points.
\method, which makes the same request, has a Mean of $56.6\%$ and $48.4\%$ and a standard deviation of $2.0$ and $6.0$ points.
\cref{tab:unknown} locates the cause in the output format.
On average $19.3\%$ of Qwen2-VL's answers and $31.8\%$ of LLaVA's are unusable under ICL-R on EmbSpatial-Bench, against $0.0\%$ and $6.3\%$ under \method; on SpatialMQA the corresponding figures are $4.3\%$ and $13.9\%$ against $0.4\%$ and $8.6\%$.
A rationale in the demonstration shows the model how a chain ends, and the answer becomes recoverable again.
For Qwen2.5-VL and Phi, whose format is stable under every regime, the two methods are equivalent on average (at most $1.1$ points apart), so the rationales cost nothing where they are not needed.
Stability is nonetheless relative and not absolute: direct ICL, which produces a single letter, remains the most regular regime, and Phi shows isolated collapses under \method, five of its 1{,}920 runs losing more than a third of the answers, all with eight text-only demonstrations.

\begin{table*}[t]
\centering
\footnotesize
\setlength{\tabcolsep}{2.2pt}
\providecolor{scorebg}{gray}{0.90}
\begin{subtable}[t]{0.485\textwidth}
\centering
\begin{adjustbox}{max width=\linewidth}
\scalebox{0.85}{
\begin{tabular}{@{}ll c ccc ccc@{}}
\toprule
 & & & \multicolumn{3}{c}{Text-only} & \multicolumn{3}{c}{Multimodal} \\
\cmidrule(lr){4-6}\cmidrule(lr){7-9}
Model & Method & $N{=}0$ & $N{=}1$ & $4$ & $8$ & $N{=}1$ & $4$ & $8$ \\
\midrule
 & ICL & 60.7 & 58.9 & 59.8 & 59.2 & 60.9 & \textbf{62.1} & 61.3 \\
 & ICL-R & \textbf{60.4} & 59.8 & 56.0 & 49.5 & 53.7 & 39.5 & 35.2 \\
\rowcolor{scorebg}\cellcolor{white}\multirow{-3}{*}{Qwen2-VL} & SCoRE & 60.4 & 61.0 & 61.8 & 61.0 & 61.0 & 62.5 & \textbf{64.0} \\
\addlinespace
 & ICL & 67.2 & 66.8 & 67.7 & 67.0 & 67.7 & \textbf{69.2} & 68.5 \\
 & ICL-R & 62.2 & 65.7 & 65.9 & 66.3 & 63.9 & 65.2 & \textbf{66.8} \\
\rowcolor{scorebg}\cellcolor{white}\multirow{-3}{*}{Qwen2.5-VL} & SCoRE & 62.2 & 67.0 & 66.6 & 66.1 & \textbf{67.3} & 66.2 & 66.3 \\
\addlinespace
 & ICL & 40.8 & 45.6 & 45.0 & \textbf{45.9} & 42.2 & 40.1 & 39.0 \\
 & ICL-R & 41.5 & 39.8 & \textbf{43.2} & 42.5 & 27.8 & 27.4 & 27.0 \\
\rowcolor{scorebg}\cellcolor{white}\multirow{-3}{*}{LLaVA-1.6} & SCoRE & 41.5 & 58.8 & \textbf{59.0} & 55.9 & 55.7 & 49.7 & 46.6 \\
\addlinespace
 & ICL & \textbf{53.6} & 52.3 & 52.7 & 52.2 & 53.5 & 50.4 & 49.7 \\
 & ICL-R & 52.9 & 52.9 & 53.6 & \textbf{54.1} & 54.0 & 51.6 & 50.0 \\
\rowcolor{scorebg}\cellcolor{white}\multirow{-3}{*}{Phi-3.5-V} & SCoRE & 52.9 & 55.9 & 54.6 & 54.7 & \textbf{55.9} & 53.4 & 52.5 \\
\bottomrule
\end{tabular}}
\end{adjustbox}
\caption{EmbSpatial}
\end{subtable}\hfill
\begin{subtable}[t]{0.485\textwidth}
\centering
\begin{adjustbox}{max width=\linewidth}
\scalebox{0.85}{
\begin{tabular}{@{}ll c ccc ccc@{}}
\toprule
 & & & \multicolumn{3}{c}{Text-only} & \multicolumn{3}{c}{Multimodal} \\
\cmidrule(lr){4-6}\cmidrule(lr){7-9}
Model & Method & $N{=}0$ & $N{=}1$ & $4$ & $8$ & $N{=}1$ & $4$ & $8$ \\
\midrule
 & ICL & 31.0 & \textbf{32.6} & 31.6 & 32.3 & 31.6 & 30.7 & 32.0 \\
 & ICL-R & 32.4 & 35.1 & 35.2 & 35.4 & \textbf{36.3} & 34.5 & 33.2 \\
\rowcolor{scorebg}\cellcolor{white}\multirow{-3}{*}{Qwen2-VL} & SCoRE & 32.4 & 37.3 & 36.7 & 36.2 & \textbf{38.1} & 37.8 & 36.8 \\
\addlinespace
 & ICL & 35.9 & \textbf{37.3} & 36.8 & 36.2 & 37.1 & 36.7 & 36.7 \\
 & ICL-R & 37.7 & 38.6 & \textbf{40.1} & 40.1 & 37.5 & 38.4 & 40.1 \\
\rowcolor{scorebg}\cellcolor{white}\multirow{-3}{*}{Qwen2.5-VL} & SCoRE & 37.7 & \textbf{40.3} & 39.6 & 40.0 & 39.9 & 38.6 & 39.0 \\
\addlinespace
 & ICL & \textbf{32.4} & 30.7 & 30.6 & 30.4 & 29.9 & 29.6 & 30.2 \\
 & ICL-R & 25.7 & \textbf{28.8} & 28.2 & 27.6 & 25.6 & 25.4 & 24.7 \\
\rowcolor{scorebg}\cellcolor{white}\multirow{-3}{*}{LLaVA-1.6} & SCoRE & 25.7 & \textbf{33.4} & 33.2 & 31.9 & 31.2 & 29.4 & 27.3 \\
\addlinespace
 & ICL & 30.9 & \textbf{31.6} & 30.8 & 30.9 & 30.9 & 30.3 & 29.9 \\
 & ICL-R & 31.8 & 33.8 & 33.4 & \textbf{34.0} & 31.9 & 33.1 & 32.5 \\
\rowcolor{scorebg}\cellcolor{white}\multirow{-3}{*}{Phi-3.5-V} & SCoRE & 31.8 & 34.4 & 34.3 & 33.5 & \textbf{35.5} & 34.4 & 32.9 \\
\bottomrule
\end{tabular}}
\end{adjustbox}
\caption{SpatialMQA}
\end{subtable}
\caption{\textbf{Text-only vs.\ multimodal demonstrations vs.\ shots $N$.} Peak accuracy (\%) over the remaining axes; $N{=}0$ is the zero-shot run with the same reasoning setting. SCoRE shaded; best per row in bold.}
\label{tab:shots}
\end{table*}

\subsection{What matters in a demonstration}
\label{sec:ablation}

\paragraph{Number and modality of demonstrations.}
\cref{tab:shots} follows the three in-context regimes as demonstrations are added.
For \method one worked example is usually enough: accuracy peaks at $N{=}1$ in 13 of the 16 (model, benchmark, modality) rows and then declines or stays flat.
The clearest exception is Qwen2-VL on EmbSpatial-Bench with multimodal demonstrations, which rises from $61.0\%$ to $64.0\%$ at $N{=}8$.
The contrast with ICL-R is sharpest for the same model: with multimodal demonstrations ICL-R falls from $53.7\%$ to $35.2\%$ as $N$ grows from $1$ to $8$, its share of unusable answers rising from $15.9\%$ to $39.2\%$ on average, whereas \method stays between $61.0\%$ and $64.0\%$.
Whether demonstrations should carry their image has no general answer.
The best text-only and the best multimodal configuration of \method are within $1.1$ points for Qwen2.5-VL and Phi; Qwen2-VL prefers images ($+2.2$ on EmbSpatial-Bench) and LLaVA is hurt by them ($-3.3$ and $-2.2$).
LLaVA's loss is again a format failure: its average share of unusable answers under \method on EmbSpatial-Bench grows from $0.2\%$ to $1.4\%$ with text-only demonstrations and from $2.5\%$ to $18.7\%$ with multimodal ones as $N$ goes from $1$ to $8$.

\vspace{1mm}
\noindent\textbf{Sampling budget, retrieval, and source.}
If demonstrations acted through their content, three things should help: more trajectories to choose from, demonstrations closer to the query, and a source closer to the target scenes.
None of them does.
With a larger budget the pool looks better on paper, since the share of context tasks for which at least one trajectory reaches the label rises from $46.0$--$67.6\%$ at $K{=}1$ to $89.6$--$93.9\%$ at $K{=}16$; the majority vote, however, gains at most $5.1$ points, and on the test set the peak accuracy of \method moves by at most $2.5$ points across $K$, with no value of $K$ that is best throughout.
Retrieval by text or image embedding changes the peak accuracy of \method by $-0.7$ to $+1.9$ points against random sampling; only tag overlap shows a consistent tendency on EmbSpatial-Bench ($+1.0$ to $+4.1$), which cannot be separated from the preference for stable rationales that the random variant lacks.
The spread between the best and the worst context source is $4.1$ points for Qwen2-VL on EmbSpatial-Bench and at most $2.4$ in the other seven pairs, and no source wins consistently, so flat 2D shapes serve real indoor scenes about as well as 3D renders do.
Together with the equivalence of SG and AC, these results suggest that a demonstration helps mainly by showing the form of a grounded chain: a small budget and the cheapest source are sufficient, because what transfers is the procedure and not the scene.

\begin{figure*}[t]
\centering
\setlength{\tabcolsep}{1pt}
\begin{tabular}{@{}ccccc@{}}
 & \footnotesize Qwen2-VL & \footnotesize Qwen2.5-VL & \footnotesize LLaVA-1.6 & \footnotesize Phi-3.5-V \\
\raisebox{0.32in}{\rotatebox{90}{\footnotesize EmbSpatial}} &
\includegraphics[width=0.24\textwidth]{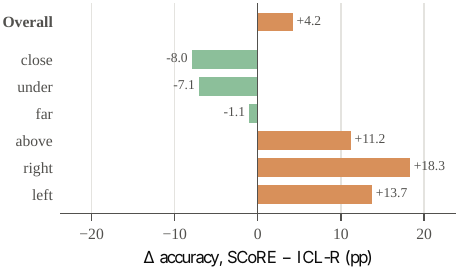} &
\includegraphics[width=0.24\textwidth]{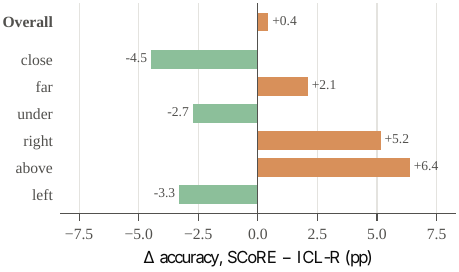} &
\includegraphics[width=0.24\textwidth]{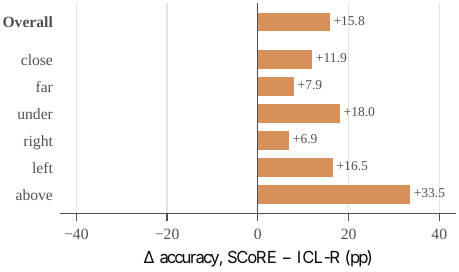} &
\includegraphics[width=0.24\textwidth]{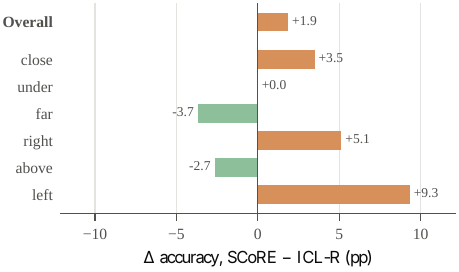} \\
\raisebox{0.12in}{\rotatebox{90}{\footnotesize SpatialMQA}} &
\includegraphics[width=0.24\textwidth]{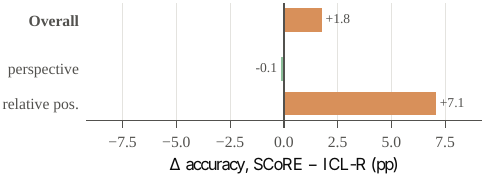} &
\includegraphics[width=0.24\textwidth]{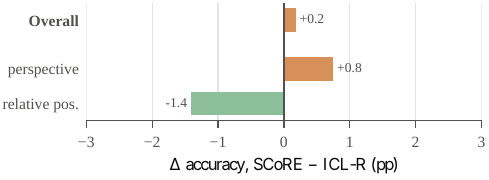} &
\includegraphics[width=0.24\textwidth]{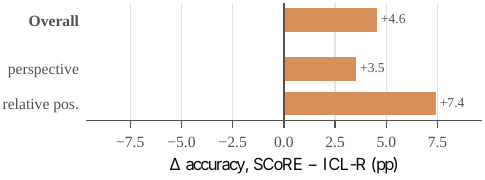} &
\includegraphics[width=0.24\textwidth]{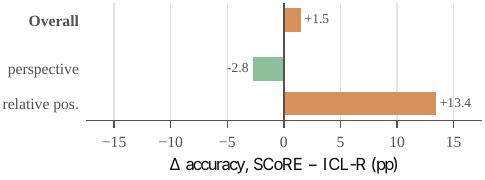}
\end{tabular}
\caption{\textbf{Gain of \method over ICL-R by question type} (points). Both methods use their best overall configuration, selected on total accuracy and not per type; Overall is the difference on the whole test part. Orange: \method better; other color: ICL-R better. Horizontal scales differ across panels.}
\label{fig:qtype}
\end{figure*}

\subsection{Effect on answer-letter bias}
\label{sec:bias}

\begin{table}[!ht]
\centering
\footnotesize
\setlength{\tabcolsep}{3.0pt}
\providecolor{scorebg}{gray}{0.90}
\begin{adjustbox}{max width=\linewidth}
\begin{tabular}{@{}l cccc>{\columncolor{scorebg}}c cccc>{\columncolor{scorebg}}c@{}}
\toprule
 & \multicolumn{5}{c}{EmbSpatial} & \multicolumn{5}{c}{SpatialMQA} \\
\cmidrule(lr){2-6}\cmidrule(lr){7-11}
Model & ZS & ZS-R & ICL & ICL-R & SCoRE & ZS & ZS-R & ICL & ICL-R & SCoRE \\
\midrule
Qwen2-VL & \textbf{2.5} & 5.9 & 3.3 & 10.2 & 8.2 & 13.5 & 21.1 & 21.2 & \textbf{4.3} & 13.2 \\
Qwen2.5-VL & 3.7 & 5.0 & \textbf{2.0} & 2.2 & 6.5 & 13.8 & \textbf{7.2} & 15.0 & 10.3 & 10.7 \\
LLaVA-1.6 & 37.5 & 24.5 & 39.3 & 26.7 & \textbf{9.6} & 39.3 & 21.6 & 57.6 & 24.3 & \textbf{20.8} \\
Phi-3.5-V & 3.8 & \textbf{3.2} & 6.6 & 7.0 & 5.9 & 18.7 & 9.8 & 21.7 & 8.9 & \textbf{8.5} \\
\bottomrule
\end{tabular}
\end{adjustbox}
\caption{\textbf{Answer-letter bias $B$} (points; \cref{eq:bias}): half the summed absolute difference between predicted and true letter shares, for the best configuration of each method. $0$ means that the predicted letters follow the true distribution. SCoRE shaded; lowest per row and dataset in bold.}
\label{tab:bias}
\end{table}

A multiple-choice model can be wrong in a structured way, by preferring a letter regardless of the image; if worked examples make it derive the answer from the scene, this prior should weaken.
With $p_\ell$ the share of predictions on letter $\ell$ and $g_\ell$ the share of questions whose correct option is $\ell$, \cref{tab:bias} reports
\begin{equation}
  B=\tfrac12\sum_{\ell}\left|p_\ell-g_\ell\right|,
  \label{eq:bias}
\end{equation}
the share of answers that would have to change letter for the predictions to follow the true distribution.

The strongest prior belongs to LLaVA and is tied to direct answering: on EmbSpatial-Bench it selects \emph{A} for $56.5\%$ of the questions against a true share of $24.8\%$, and demonstrations without reasoning reinforce the habit ($B$ from $37.5$ to $39.3$, and to $57.6$ on SpatialMQA).
Asking for reasoning removes part of the collapse ($B=24.5$) and \method most of what is left ($B=9.6$), so the $13.1$-point accuracy gain of \cref{sec:main} comes with a change of behavior: the model stops answering with its prior.
Phi on SpatialMQA follows the same pattern, from $18.7$ and $21.7$ under the direct regimes to $8.5$ under \method.
The effect is not general.
On SpatialMQA the bias of LLaVA is displaced to another letter and not removed ($20.8$ against $21.6$ for zero-shot reasoning), and the Qwen models, close to calibrated when they answer directly on EmbSpatial-Bench ($B\le3.7$), acquire a mild preference for the first option under every reasoning regime ($8.2$ and $6.5$ with \method).
\method has the lowest $B$ in three of the eight pairs and a lower $B$ than ICL-R in five.
It therefore acts as a de-biasing device where a strong letter prior exists and reasoning alone does not remove it, which is also where its accuracy gains are largest, and not as a general remedy.

\subsection{Where the gains are}
\label{sec:tasktype}

\cref{fig:qtype} breaks the difference between \method and its closest control, ICL-R, down by question type.
On EmbSpatial-Bench the gains concentrate on the directional relations: \emph{right} improves for all four models ($+5.1$ to $+18.3$ points) and LLaVA improves on every relation, whereas \emph{close} declines for both Qwen models ($-8.0$ and $-4.5$).
Overall 15 of the 24 (model, relation) cells improve and 8 regress, so an aggregate gain of a few points coexists with losses on entire relations.
On SpatialMQA, questions about the relative position of two entities improve for three models ($+7.1$ to $+13.4$ points), whereas questions posed from the viewpoint of an entity in the image, 793 of the 1{,}076 test questions, change by $-2.8$ to $+3.5$ points and remain between $24.7\%$ and $32.9\%$ for every method and model, close to chance.
Perspective substitution is thus the part of spatial reasoning that no synthetic demonstration examined here improves, and the reason why accuracies on SpatialMQA stay low.

\section{Conclusion}
\label{sec:conclusion}

We studied the effectiveness of synthetic in-context demonstrations for improving spatial reasoning in frozen VLMs. We introduced \method, which refines these demonstrations using grounded reasoning trajectories. Across four models and two real-image benchmarks, \method achieves the highest accuracy in seven of eight model--benchmark pairs and improves output stability, although gains depend on the model and benchmark. Ablations show that one worked example and a low-cost synthetic source are often sufficient.

\vspace{1mm}
\noindent\textbf{Limitations and future work.}
Our study uses single greedy runs, four 7B-scale models, MCQ, and a lexical grounding score that cannot verify object locations. Future work could probe visual encoders~\cite{iclrblog2026spatialawareness}, automate configuration selection, design demonstrations for perspective substitution~\cite{zhu2022scenegraph}, and compare against fine-tuned models as upper-bound.

\section{LLM Usage Statement}
We used Anthropic's Claude (Sonnet 5.5) to support parts of this work. The model helped with code and implementation by generating code that the authors then reviewed, edited and approved. For writing and editing, related work and citations, experimental design and analysis, figures, and research ideas and conclusions, its role was limited to editing or refining content the authors wrote themselves. We did not use LLMs or other AI tools to create, synthesize or annotate data, except for automatically generating tags from the questions, as described in \cref{sec:app_tags}. We also gave the manuscript to Claude to get reviewer-style feedback. The authors checked all model outputs and take full responsibility for everything in this paper.
{
    \small
    \bibliographystyle{ieeenat_fullname}
    \bibliography{main}
}

\clearpage
\setcounter{page}{1}
\maketitlesupplementary
\appendix

\etocdepthtag.toc{appendix}          
\etocsettagdepth{mainpaper}{none}    
\etocsettagdepth{appendix}{subsection} 
\etocsettocstyle{\section*{Table of contents}}{}
\tableofcontents


\section{Implementation details}
\label{sec:app_impl}
In this section, we provide the implementation details of \method, which include the score used for scoring rationales (\cref{sec:app_score}) and the algorithm of \method (\cref{sec:app_algorithm}).

\subsection{Spatial-grounding score}
\label{sec:app_score}
The extracted rationale maximizes the spatial-grounding score, introduced in Sec. 3.3.3,
\begin{equation}
\begin{aligned}
  S(r)={}& w_1\min(N_{\text{bbox}},4)+w_2\tfrac{N_{\text{spatial}}}{N_{\text{total}}}+w_4\,\sigma_{\text{struct}}(r)\\
  &-w_3\Big(1-e^{-\frac{(N_{\text{total}}-n_{\text{opt}})^2}{2\sigma^2}}\Big)-P_{\text{rep}}(r),
\end{aligned}
\label{eq:score}
\end{equation}
where $N_{\text{bbox}}$ counts geometrically valid boxes, $N_{\text{spatial}}$ the spatial terms among the $N_{\text{total}}$ words, and $\sigma_{\text{struct}}\in[0,1]$ the fraction of the three steps that have content; the Gaussian term penalizes rationales far from a target length $n_{\text{opt}}$, and $P_{\text{rep}}$ penalizes degenerate loops through the share of repeated word trigrams.
The experiments use $(w_1,w_2,w_3,w_4)=(0.8,\,7.0,\,1.2,\,0.8)$, $n_{\text{opt}}{=}85$ and $\sigma{=}35$ words, and a context task is stable only if $S(r^*)\ge S_{\min}=0.3$.

\subsection{Complete algorithm}
\label{sec:app_algorithm}
\begin{figure*}[t]
\centering
\begin{tikzpicture}[
  font=\footnotesize,
  box/.style={draw=black!65, rounded corners=2pt, fill=#1, minimum height=0.80in, text width=1.12in, align=center, inner sep=2.5pt},
  arr/.style={-{Stealth[length=4.5pt,width=3.5pt]}, line width=0.8pt, black!70},
  rowlab/.style={font=\footnotesize\bfseries, text=cvprblue!85!black, anchor=west},
]
\newcommand{\offline}{\tikz[baseline=-0.6ex]\fill[gray!60] (0,0) circle (0.6ex);}
\newcommand{\online}{\tikz[baseline=-0.6ex]\fill[green!45!black] (0,0) circle (0.6ex);}
\colorlet{offc}{cvprblue!10}
\colorlet{onc}{orange!14}
\node[box=offc] (a1) at (0,0) {
\textbf{Synthetic sources}\\1179 samples from 4 datasets\\(Primitive, QuickDraw,\\Blender, CLEVR)
{\color{black!25}\rule{2.6cm}{0.4pt}}\\
\S \ref{sec:data_generation}
};
\node[box=offc, right=0.18in of a1] (a2) {
\textbf{Tag \& align}\\support LLM: tags $T$;\\question restyled to the\\evaluation benchmark
{\color{black!25}\rule{2.6cm}{0.4pt}}\\
\S \ref{sec:app_tags}
};
\node[box=offc, right=0.18in of a2] (a3) {
\textbf{Sample $K$ rationales}\\$\{(r_k,\hat y_k)\}\!\sim\! f_\theta(P(i);\tau)$\\target VLM, using\\rationale template
{\color{black!25}\rule{2.6cm}{0.4pt}}\\
\S 3.3.1, \ref{sec:app_rationale}
};
\node[box=offc, right=0.18in of a3] (a4) {
\textbf{Rationale refinement and scoring}\\SG: paths with $\hat y_k{=}y_i$\\AC: paths with $\hat y_k{=}y^{*}$\\$r^{*}=\arg\max S(r)$
{\color{black!25}\rule{2.6cm}{0.4pt}}\\
\S 3.3.2, 3.3.3
};
\node[box=offc, right=0.18in of a4] (a5) {
\textbf{Rationale bank}\\stable set $\mathcal S_\text{stable}$ ($s_i{=}1$),\\fallback set $\mathcal S_\text{fallback}$\\(cached per model)
{\color{black!25}\rule{2.6cm}{0.4pt}}\\
\S 3.3.3
};
\node[box=onc, below=0.86in of a1] (b1) {
\textbf{Query} $q$\\real image + question\\(EmbSpatial-Bench,\\SpatialMQA)
{\color{black!25}\rule{2.6cm}{0.4pt}}\\
\S \ref{sec:evaluation_benchmarks}
};
\node[box=onc, right=0.18in of b1] (b2) {
\textbf{Retrieval}\\$\mathcal S_\text{stable}$ before $\mathcal S_\text{fallback}$; sources:\\tags, text or image\\embedding, or random
{\color{black!25}\rule{2.6cm}{0.4pt}}\\
\S 3.3.4
};
\node[box=onc, right=0.18in of b2] (b3) {
\textbf{Prompt}\\instructions + $N$ worked\\examples with rationale\\(w/ or w/o their images) + $q$
{\color{black!25}\rule{2.6cm}{0.4pt}}\\
\S \ref{sec:inference_prompts}
};
\node[box=onc, right=0.18in of b3] (b4) {\textbf{Target VLM}\\frozen weights; reasons following rationale template, greedy\\decoding};
\node[box=onc, right=0.18in of b4] (b5) {
\textbf{Parser} $\mathcal E(\cdot)$\\4 deterministic tiers\\$\to$ option key,\\else \textsc{unknown}
{\color{black!25}\rule{2.6cm}{0.4pt}}\\
\S 3.3.5
};
\foreach \i/\j in {a1/a2,a2/a3,a3/a4,a4/a5,b1/b2,b2/b3,b3/b4,b4/b5} \draw[arr] (\i) -- (\j);
\draw[arr] (a5.south) -- ++(0,-0.2in) coordinate (turn) -| (b2.north);
\node[font=\scriptsize, anchor=west] at ([xshift=3pt]turn) {demonstrations};
\node[inner sep=0pt, above=15pt of a3] (offtop) {};
\node[inner sep=0pt, above=15pt of b3] (ontop) {};
\node[inner sep=0pt, below=1pt of b3] (onbot) {};
\begin{scope}[on background layer]
  \node[draw=cvprblue!60, dashed, rounded corners=3pt, fit=(a1)(a5)(offtop), inner xsep=5pt, inner ysep=4pt] (off) {};
  \node[draw=orange!70, dashed, rounded corners=3pt, fit=(b1)(b5)(ontop)(onbot), inner xsep=5pt, inner ysep=4pt] (on) {};
\end{scope}
\node[rowlab, anchor=north east] at ([xshift=-5pt,yshift=-3pt]off.north east) {Extracting rationales from in-context samples (offline \offline{}, once per model and source dataset)};
\node[rowlab, anchor=north east, text=orange!60!black] at ([xshift=-5pt,yshift=-3pt]on.north east) {Inference (online \online{}, per query)};
\end{tikzpicture}
\caption{\textbf{Overview of the \method framework.} \textbf{(Top) Extracting rationale from in-context samples}. Extracts rationales from synthetic dataset of in-context demonstrations. Done offline, every sample of a synthetic source is tagged, restyled to the evaluation benchmark, and solved $K$ times by the target VLM; one trajectory is kept as the rationale of that sample, chosen by a spatial-grounding score among those that reach the labelled answer (SG) or the majority answer (AC). \textbf{(Bottom) Inference}. Done online, $N$ demonstrations are retrieved for each query (from the top part of the pipeline), stable ones first, and shown as worked-out examples; the frozen VLM reasons on the query and a deterministic parser extracts the option.}
\label{fig:pipeline}
\end{figure*}
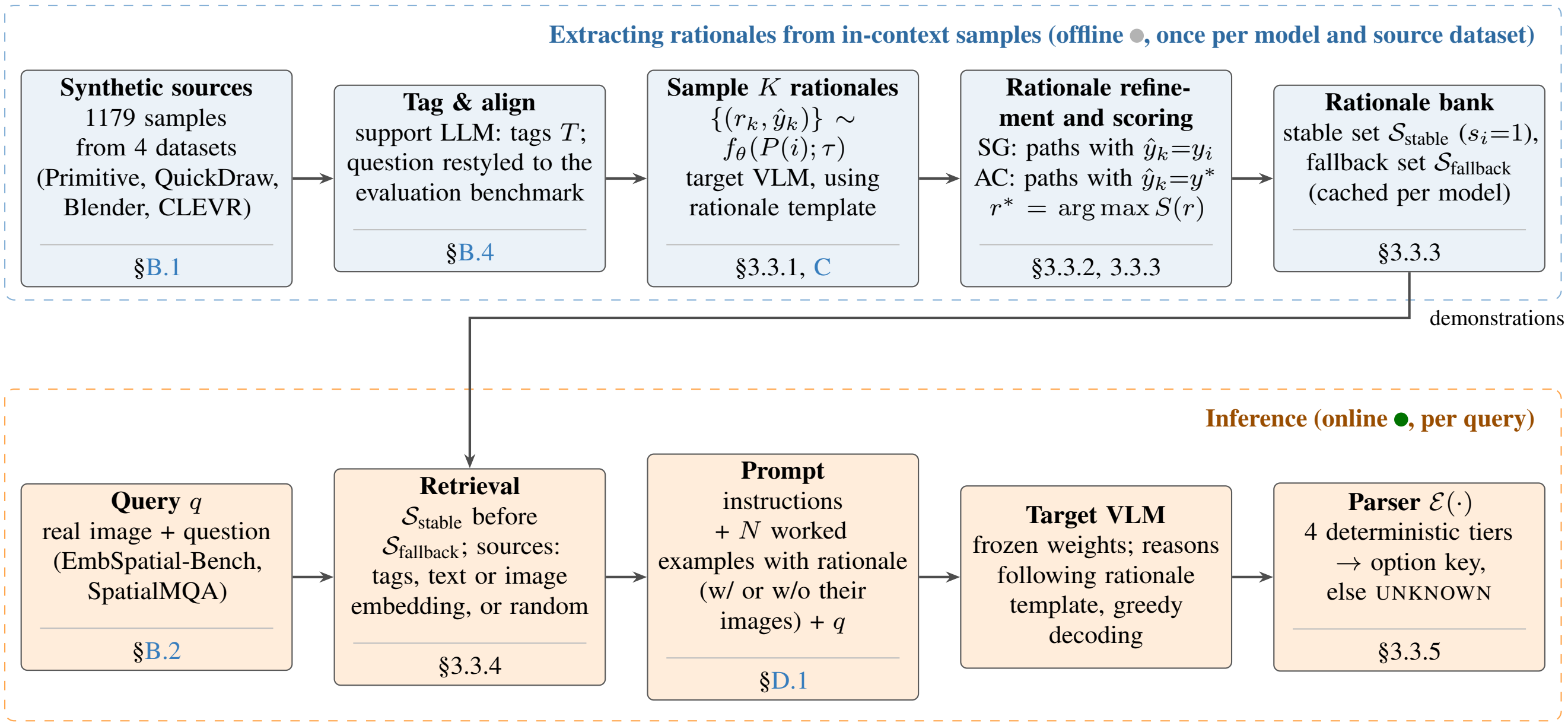

\cref{alg:score} lists the complete algorithm of \method and Fig. \ref{fig:pipeline} gives an overview of the inference pipeline.

\begin{algorithm}[h]
\caption{\method's in-context demonstrations and inference.}
\label{alg:score}
\footnotesize
\begin{algorithmic}[1]
\Require demonstration pool $\mathcal M$; query $q$; policy $\in\{$SG, AC$\}$; $K,N,\theta,\tau,S_{\min}$
\ForAll{$i\in\mathcal M$} \Comment{offline}
  \State sample $K$ trajectories $\{(r_k,\hat y_k)\}$ \hfill (Eq. (1))
  \State $\mathcal R_i\!\gets\!\{r_k\mid \hat y_k{=}y_i\}$ (SG) \textbf{or} $\{r_k\mid \hat y_k{=}y^{*}\}$ (AC)
  \State $r^*\!\gets\!\argmax_{r\in\mathcal R_i} S(r)$ \hfill (\cref{eq:score})
  \State $s_i\!\gets\![\alpha_i$ or $\gamma_i\ge\theta]\wedge[S(r^*)\ge S_{\min}]$ \hfill 
\EndFor
\State split $\mathcal M\setminus\{q\}$ into $\mathcal S_\text{stable},\mathcal S_\text{fallback}$; order each by similarity to $q$ \Comment{online}
\State $\mathcal K_q\gets$ $N$ demonstrations from $\mathcal S_\text{stable}$, then $\mathcal S_\text{fallback}$, via the diversity filter
\State \Return $\mathcal E\big(f_\theta(P(q,\mathcal K_q))\big)$
\end{algorithmic}
\end{algorithm}

\section{Benchmark construction}
\label{sec:app_dataset}

In this section we provide details of how we generate the synthetic in-context demonstrations (\cref{sec:data_generation}), describe the evaluation benchmarks (\cref{sec:evaluation_benchmarks}) and newly-introduced question types (\cref{sec:app_qtypes}) and tag taxonomy (\cref{sec:app_tags}).

\subsection{Synthetic data sources}
\label{sec:data_generation}

\begin{figure*}[t]
\centering
\includegraphics[width=\textwidth]{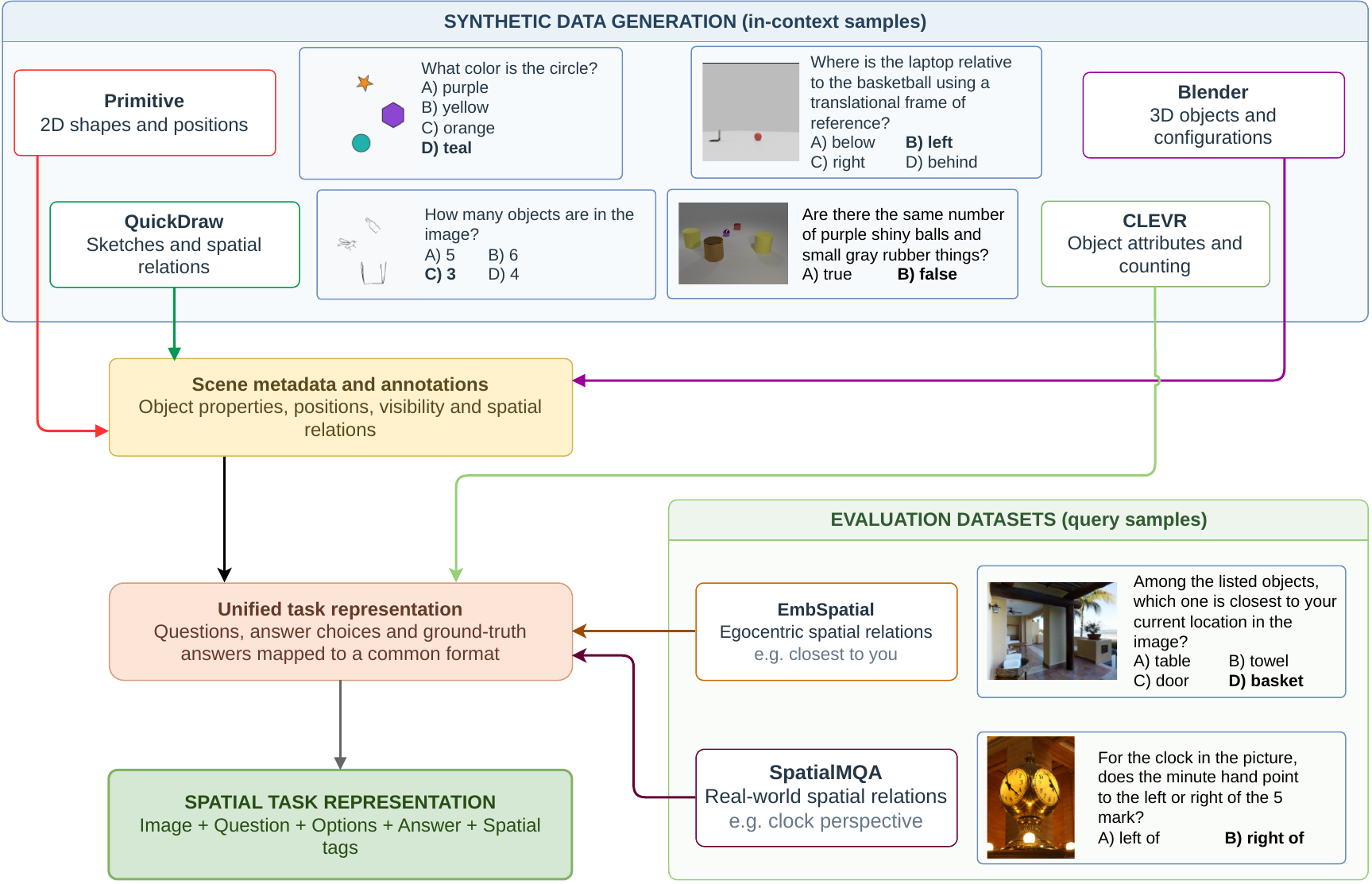}
\caption{\textbf{Overview of the dataset construction pipeline}. We generate synthetic scenes using Primitive, QuickDraw, and Blender, and use their scene metadata to obtain object properties and spatial relationships. We also include the existing synthetic dataset CLEVR~\cite{johnson2017clevr} in the source datasets. We use real-world datasets EmbSpatial-Bench~\cite{du2024embspatial}, and SpatialMQA~\cite{liu2025spatialmqa} as target datasets. All six sources are converted into a common task representation consisting of an image, question, answer options, ground-truth answer, and spatial tags.}
\label{fig:data_pipeline}
\end{figure*}

In Fig.~\ref{fig:data_pipeline}, we give an overview of how we construct the synthetic dataset of in-context demonstrations introduced in Sec. 3.2. To make the different sources compatible, we convert all examples into a common representation containing an image $x^\text{vis}$, a question $x^\text{txt}$, answer options $O$, a ground-truth answer $y \in O$.

\vspace{1mm}
\noindent\textbf{Primitive}. To create simple 2D scenes with controlled object arrangements, we render geometric primitives (e.g., circles, squares, and triangles) on a blank canvas. Each primitive is assigned a random color, rotation, and size, and is placed at one of five predefined locations on the canvas, such as the center, left, and right. Each scene contains fewer than five objects ($N < 5$), and a new object is added only if it does not overlap with any existing one. The resulting scene metadata records each object's shape, color, and position. We use it to generate questions and ground-truth answers about object counting, color identification, absolute positions, and relative positions.

\vspace{1mm}
\noindent\textbf{QuickDraw}. To test whether models generalize beyond clean geometric shapes, we build scenes from hand-drawn sketches in the QuickDraw \cite{ha2017quickdraw} collection. These scenes follow the same procedure as Primitive: each sketch is given a random rotation and size and placed at one of the five predefined locations. Each scene again contains fewer than five non-overlapping objects ($N < 5$). Because QuickDraw sketches are drawn as strokes, they have more varied and irregular appearances than primitives, and thus more challenging from a recognition point of view. The scene metadata supports questions about object counting, absolute positions, and relative positions, as well as object category recognition.

\vspace{1mm}
\noindent\textbf{Blender}. To include rendered 3D scenes and more varied spatial configurations, we use Blender \cite{pang2025forg3d} to combine objects from an available collection. Object pairs are placed at different positions and rotations selected from predefined configurations. We check that both objects remain at least partially visible to ensure that their spatial relationships can be observed. Scene metadata is then used to generate questions and ground-truth answers about object counting, focal positions, and relative, translational, and reflectional relationships.

For the procedurally generated synthetic data from Blender, the labels come from deterministic operators.
A planar offset $\Delta\mathbf p=(\Delta x,\Delta y)$ is quantized into eight sectors through $\theta=\operatorname{atan2}(\Delta y,\Delta x)$, and 3D points are mapped to the camera frame, $\mathbf p_{\text{cam}}=\mathbf R\,\mathbf p_{\text{world}}+\mathbf t$, where depth predicates are read from the camera $z$-axis.

\vspace{1mm}
\noindent\textbf{CLEVR}. To go beyond our generated 2D scenes, we include CLEVR~\cite{johnson2017clevr}, which provides rendered 3D scenes with structured object attributes and spatial relationships. Its synthetic setting keeps the scene composition controlled while adding depth, occlusion, and 3D object arrangements. We use the original images and annotations without modification and convert the available questions and answers into our common task representation.

\subsection{Evaluation benchmarks}
\label{sec:evaluation_benchmarks}
To evaluate spatial reasoning on natural images, we utilize two real-world benchmarks as target datasets. EmbSpatial-Bench~\cite{du2024embspatial} focuses on spatial understanding from an egocentric perspective, including relationships between objects and the viewer. SpatialMQA~\cite{liu2025spatialmqa} covers spatial relationships in real-world images, including questions that require reasoning from different perspectives. As with CLEVR, we use their original images and annotations without modification and convert the available questions and answers into our common task representation. 

A pair of examples from the target datasets have been shown in \cref{fig:data_pipeline}. We refer the reader to the papers proposing these two benchmarks~\cite{du2024embspatial,liu2025spatialmqa} for more details on dataset statistics and qualitative examples.

\subsection{Question types}
\label{sec:app_qtypes}
As described in Sec. 3.2, we supplement every in-context sample with a question type $t_i$. \cref{tab:qtypes} reports all question types with their meaning and size for both the source as well as the evaluation (or target) datasets. As explained before, question types describe the spatial relationship represented by the demonstration. This information helps us to group queries and in-context demonstrations based on the relationship types, the information which we later use to report a more fine-grained analysis on how the model performs for each question type or which question types emerge as the most promising in-context demonstrations.
The question type is inherited from the source benchmark or assigned by its generator, so the same name can cover different demands in different sources.
Note that for the two evaluation benchmarks, \cref{tab:qtypes} also reports the number of questions in the test part, on which the per-type analysis of Sec. 4.5 is computed. Some examples of in-context samples $(x^\text{vis}, x^\text{txt})$ along with their question types are shown in \cref{fig:examples_tags_types}.

\begin{table*}[t]
\centering
\footnotesize
\setlength{\tabcolsep}{4pt}
\begin{tabular}{@{}llp{0.50\textwidth}rr@{}}
\toprule
\multirow{2}{*}{Dataset} & \multirow{2}{*}{Question type $t$} & \multirow{2}{*}{Description} & \multicolumn{2}{c}{Samples}\\
\cline{4-5}
& & & Train & Test \\
\midrule
\rowcolor{gray!15}
\multicolumn{5}{@{}c@{}}{\emph{Source datasets}} \\
Primitive & \texttt{relative\_position} & Planar position of one shape relative to another (\eg below, above and to the left). & 86 & -- \\
          & \texttt{focal\_position}    & Absolute position of a single shape in the image (\eg center, right). & 74 & -- \\
          & \texttt{color}              & Color of the shape found at a given position. & 74 & -- \\
          & \texttt{count}              & Number of objects in the image. & 35 & -- \\
\addlinespace
QuickDraw & \texttt{relative\_position} & Planar position of one sketch relative to another. & 146 & -- \\
          & \texttt{focal\_position}    & Absolute position of a single sketch in the image. & 113 & -- \\
          & \texttt{count}              & Number of objects in the image. & 51 & -- \\
\addlinespace
Blender & \texttt{translational\_position} & Position of one object relative to another in a translational frame: the axes of the observer are transferred to the reference object. & 75 & -- \\
        & \texttt{reflectional\_position}  & The same pair in a reflectional frame: the reference object is taken to face the observer, so the front--back axis is mirrored. & 75 & -- \\
        & \texttt{relative\_position}      & Position of one object from the perspective of the other (intrinsic frame of the reference object). & 75 & -- \\
        & \texttt{count}                   & Number of main objects in the scene. & 75 & -- \\
\addlinespace
CLEVR & \texttt{count}              & Counting or comparing the number of objects that satisfy a description. & 91 & -- \\
      & \texttt{relative\_position} & Multi-hop question in which the target is identified through spatial relations to other objects (left of, right of, behind, in front of). & 90 & -- \\
      & \texttt{color}              & Question whose answer depends on matching or querying color. & 57 & -- \\
      & \texttt{same\_relate}       & Target identified by sharing an attribute (size, material, shape) with another object. & 37 & -- \\
      & \texttt{comparison}         & Direct comparison of an attribute between two described objects. & 13 & -- \\
      & \texttt{zero\_hop}          & Existence or attribute of a single object, with no relational step. & 12 & -- \\
\midrule
\rowcolor{gray!15}
\multicolumn{5}{@{}c@{}}{\emph{Evaluation benchmarks}} \\
EmbSpatial-Bench & \texttt{above}  & Relation between two named objects; the correct option states that the first is above the second. & 596 & 188 \\
                 & \texttt{under}  & As above; the first object is below the second. & 602 & 183 \\
                 & \texttt{left}   & As above; the first object is to the left of the second, in the image frame. & 616 & 182 \\
                 & \texttt{right}  & As above; the first object is to the right of the second. & 620 & 175 \\
                 & \texttt{close}  & Depth: which of the listed objects is nearest to the observer. & 612 & 201 \\
                 & \texttt{far}    & Depth: which of the listed objects is farthest from the observer. & 594 & 190 \\
\addlinespace
SpatialMQA & \texttt{relative\_position} & Position of one entity relative to another, as seen by the camera. & 1{,}353 & 283 \\
           & \texttt{perspective\_substitution} & Position judged from a viewpoint other than the camera: that of an entity in the image (``if you were the person\dots'') or relative to a reference object with its own orientation (\eg the marks of a clock). & 4{,}039 & 793 \\
\bottomrule
\end{tabular}
\caption{\textbf{Question types of benchmarks and their descriptions.} ``Train" column denotes the number of samples in the training split, whereas the ``Test" column denotes the number of samples in the evaluation set. Note that, \method is \textbf{training-free}, therefore training samples of the evaluation benchmarks are \textit{never} used, and the training samples of the source datasets are used only for in-context demonstration.}
\label{tab:qtypes}
\end{table*}
\providecommand{\srcex}[5]{%
  \parbox[t]{1.60in}{\footnotesize\raggedright
    ``#1''\par\vspace{1pt}
    #2\par
    Answer: #3\par\vspace{2pt}
    \textbf{Question type:} \texttt{#4}\par\vspace{1pt}
    \textbf{Tags:} {\scriptsize\ttfamily #5}}}

\begin{figure*}[t]
\centering
\setlength{\tabcolsep}{0pt}
\begin{tabular}{@{}c@{\hspace{0.12in}}c@{\hspace{0.12in}}c@{\hspace{0.12in}}c@{}}
\textbf{Primitive} & \textbf{QuickDraw} & \textbf{Blender} & \textbf{CLEVR}\\[2pt]
\includegraphics[height=1.05in]{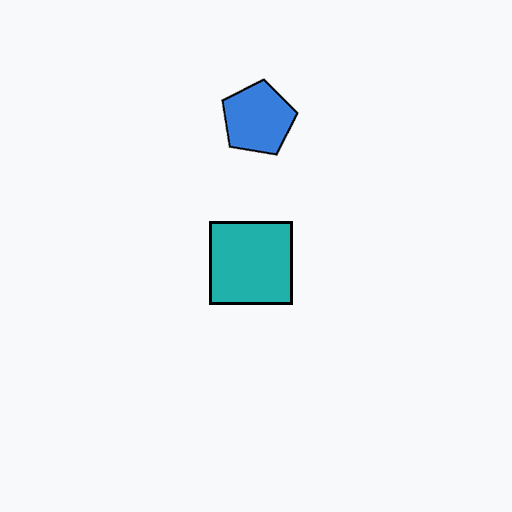} &
\includegraphics[height=1.05in]{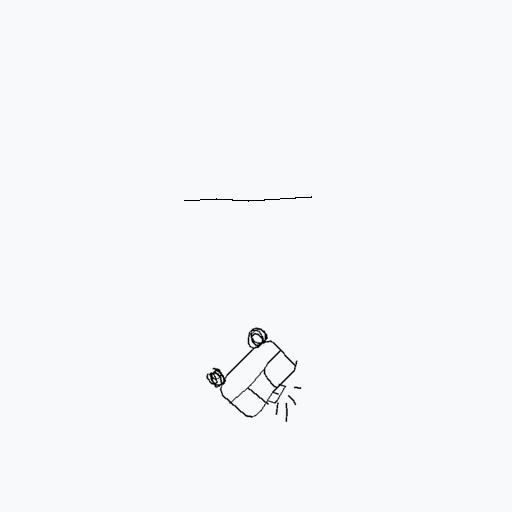} &
\includegraphics[height=1.05in]{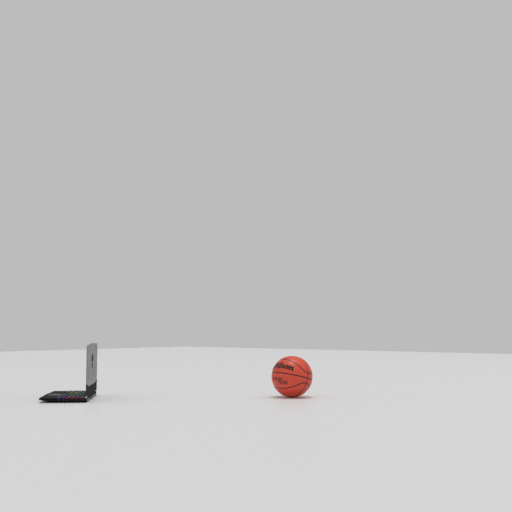} &
\includegraphics[height=1.05in]{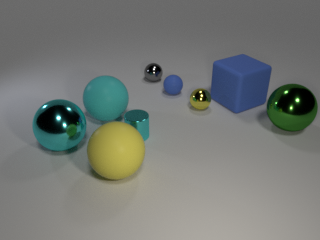}\\[4pt]
\midrule
\noalign{\vskip 4pt}
\srcex{Where is the pentagon relative to the square?}
      {(A) below and to the right, (B) left, (C) above, (D) right}{C}
      {relative\_position}
      {RELATIVE\_POSITION, NO\_ATTRIBUTE\_REQUIRED, ZERO\_HOP, DIRECT\_EVALUATION, RELATION\_SELECTION\_CHOICE} &
\srcex{Where is the line relative to the ambulance?}
      {(A) above, (B) below, (C) left, (D) below and to the left}{A}
      {relative\_position}
      {RELATIVE\_POSITION, NO\_ATTRIBUTE\_REQUIRED, ZERO\_HOP, DIRECT\_EVALUATION, RELATION\_SELECTION\_CHOICE} &
\srcex{Where is the laptop relative to the basketball using a translational frame of reference?}
      {(A) below, (B) left, (C) front, (D) right}{B}
      {translational\_position}
      {TRANSLATIONAL\_FRAME, RELATIVE\_POSITION, NO\_ATTRIBUTE\_REQUIRED, ZERO\_HOP, DIRECT\_EVALUATION, RELATION\_SELECTION\_CHOICE} &
\srcex{What number of green metal things are behind the yellow metal sphere?}
      {(A) 7, (B) 1, (C) 0, (D) 5}{C}
      {count}
      {SPATIAL\_3D, MATERIALS, COLOR\_LOOKUP, ZERO\_HOP, COUNTING, OBJECT\_SELECTION\_CHOICE}\\[6pt]
\midrule
\noalign{\vskip 4pt}
\srcex{What color is the square on the center?}
      {(A) green, (B) teal, (C) blue, (D) red}{B}
      {color}
      {ABS\_LOCATION, COLOR\_LOOKUP, ZERO\_HOP, DIRECT\_EVALUATION, ATTRIBUTE\_SELECTION\_CHOICE} &
\srcex{How many objects are in the image?}
      {(A) 5, (B) 6, (C) 2, (D) 4}{C}
      {count}
      {ABS\_LOCATION, NO\_ATTRIBUTE\_REQUIRED, ZERO\_HOP, COUNTING, OBJECT\_SELECTION\_CHOICE} &
\srcex{from the laptop's perspective, where is the basketball?}
      {(A) below, (B) left, (C) front, (D) behind}{D}
      {relative\_position}
      {INTRINSIC\_PERSPECTIVE, NO\_ATTRIBUTE\_REQUIRED, ZERO\_HOP, TRASFORMATIVE\_REASONING, RELATION\_SELECTION\_CHOICE} &
\srcex{What color is the large metallic thing that is on the left side of the tiny cylinder?}
      {(A) green, (B) brown, (C) cyan, (D) pink}{C}
      {color}
      {SPATIAL\_2D, COLOR\_LOOKUP, MATERIALS, MULTI\_HOP, FIND\_LOGIC, ATTRIBUTE\_SELECTION\_CHOICE}
\end{tabular}
\caption{\textbf{In-context source demonstrations with their question type and tag set.} For each synthetic dataset, two questions, one per row, of different type on the same image, with the question type assigned by the generator and the tag set assigned by the support LLM. Questions are shown in their original wording, before the alignment to the target benchmark.}
\label{fig:examples_tags_types}
\end{figure*}

The six question types of EmbSpatial-Bench in \cref{tab:qtypes} are the relations annotated by the benchmark's authors.
The two types of SpatialMQA in \cref{tab:qtypes} are not annotated in the benchmark and are assigned from the wording of the question: a question is labelled \texttt{perspective\_substitution} when it asks to adopt a viewpoint or names a reference object explicitly, and \texttt{relative\_position} otherwise.

\subsection{Tag taxonomy}
\label{sec:app_tags}

As described in Sec. 3.2, we use tags, which encode fine-grained semantic and logical relationships between a question $x^\text{txt}$ and the answer options $O$ in the in-context samples, during the demonstration retrieval stage of \method (see Sec. 3.3.4). The \cref{tab:tags} lists all the tags used in our source datasets, which we collectively refer as the \textit{tag taxonomy}. test part, on which the per-type analysis of Sec. 4.5 is computed. We report some examples of in-context samples $(x^\text{vis}, x^\text{txt})$ along with their tags in \cref{fig:examples_tags_types}.

We generate these tags automatically using a text-only LLM (Qwen2.5-14B-Instruct~\cite{yang2024qwen25}) that is intentionally chosen to be separate from those used in the VLMs so that preparation quality does not confound spatial ability. First, the LLM assigns to each in-context sample a set of tags $T$ from a fixed \textit{taxonomy} of 35 labels in five groups: \textit{spatial and geometric relations}, \textit{attributes and comparisons}, \textit{reasoning depth}, \textit{logical operations}, and \textit{question format}, as reported in \cref{tab:tags}. The tags describe what a question asks and how it must be solved, independently of the image, and their overlap is the similarity signal of tag-based retrieval in Eq. 4.
Second, since a synthetic question and a benchmark question may phrase the same relation very differently, each context task is rewritten in the phrasing and option format of the target benchmark, a step that we call \textit{style alignment}.
The support LLM receives one validation question per question type as a style reference and must preserve the ground truth, so the pool exists in one version per benchmark and no test question is used as a style reference. We report the prompts for extracting tags and style alignment in the top part of \cref{tab:prompts_prep}.

Given that these tags have been generated by an LLM, we manually verified the tags for a subset of 100 of 1179 in-context samples, covering all the synthetic datasets and question types, for correctness. We found them to be all correct, since the task of assigning tags from the question-options pairs is a relatively simple one. Based on this observation, we believe that the tags for all other samples should be generated correctly.

\begin{table*}[t]
\centering
\footnotesize
\setlength{\tabcolsep}{4pt}
\begin{tabular}{@{}lp{0.62\textwidth}@{}}
\toprule
Tag & Description \\
\midrule
\rowcolor{gray!15}
\multicolumn{2}{@{}c@{}}{\emph{Spatial and geometric relations (8)}} \\
\texttt{SPATIAL\_2D}             & Relations on the image plane, without depth (left, right, above, below). \\
\texttt{SPATIAL\_3D}             & Relations that involve depth, distance, or occlusion (behind, in front of, closer, farther). \\
\texttt{TOPOLOGICAL\_CONTACT}    & Contact, adjacency, containment, or overlap (touching, inside, connected). \\
\texttt{ABS\_LOCATION}           & Absolute placement of an object in the image or on a canonical grid. \\
\texttt{INTRINSIC\_PERSPECTIVE}  & Orientation that depends on the viewpoint of an observer or of an oriented object. \\
\texttt{RELATIVE\_POSITION}      & Object-centric relation between two or more entities, independent of the image frame (next to, between, relative to). \\
\texttt{TRANSLATIONAL\_FRAME}    & Frame of the camera translated onto the reference object, with the viewing axes kept fixed. \\
\texttt{REFLECTIONAL\_FRAME}     & Mirrored frame in which the reference object faces the camera, so that front and back are inverted. \\
\midrule
\rowcolor{gray!15}
\multicolumn{2}{@{}c@{}}{\emph{Attributes and comparisons (10)}} \\
\texttt{NO\_ATTRIBUTE\_REQUIRED} & The question neither queries nor filters by any visual attribute. \\
\texttt{COLOR\_LOOKUP}           & Identification of the color of an object. \\
\texttt{MATERIALS}               & Identification of the material of an object. \\
\texttt{OBJECT\_IDENTIFICATION}  & Presence or category of an object. \\
\texttt{PROPERTY\_LOOKUP}        & Generic visual attribute such as shape, texture, or pattern. \\
\texttt{ATTRIBUTE\_MATCHING}     & Check that two objects share the same attribute. \\
\texttt{METRIC\_COMPARISON}      & Comparison of physical size or dimension. \\
\texttt{SIMILARITY\_LOOKUP}      & Assessment of visual or structural likeness. \\
\texttt{SAME\_RELATE}            & Search for the objects that share an attribute with a given one. \\
\texttt{COMPARISON}              & Comparison of attributes or positions across several entities. \\
\midrule
\rowcolor{gray!15}
\multicolumn{2}{@{}c@{}}{\emph{Reasoning depth (2)}} \\
\texttt{ZERO\_HOP}               & Direct lookup on a single object, with no relational chain. \\
\texttt{MULTI\_HOP}              & Chain of relations across several objects (A $\to$ B $\to$ C). \\
\midrule
\rowcolor{gray!15}
\multicolumn{2}{@{}c@{}}{\emph{Logical operations (11)}} \\
\texttt{DIRECT\_EVALUATION}        & Direct visual or spatial evaluation, with no logical operator. \\
\texttt{COUNTING}                  & Enumeration, quantity check, or numerical aggregation. \\
\texttt{FIND\_LOGIC}               & Search for the object or relation that satisfies given conditions (``where is\dots'', ``find the\dots''). \\
\texttt{TRASFORMATIVE\_REASONING}  & Change of perspective or of reference frame, viewpoint exchange, or rotation of coordinates. \\
\texttt{NEGATION\_LOGIC}           & Absence, exclusion, or explicit negation (not, except, missing). \\
\texttt{BOOLEAN\_LOGIC}            & Combination of conditions through logical operators (and, or, both). \\
\texttt{QUANTIFIER\_LOGIC}         & Reasoning over sets through quantifiers (all, every, some, most). \\
\texttt{EXISTENCE\_CHECK}          & Binary check that an object exists. \\
\texttt{TRANSITIVE\_REASONING}     & Deduction of a new relation from a chain of known ones. \\
\texttt{COUNTERFACTUAL\_LOGIC}     & Hypothetical reasoning (``if X were moved\dots''). \\
\texttt{PATH\_NAVIGATION}          & Paths, trajectories, connectivity, or reachability. \\
\midrule
\rowcolor{gray!15}
\multicolumn{2}{@{}c@{}}{\emph{Question format (4)}} \\
\texttt{YES\_NO\_VERIFICATION}         & Binary verification of a spatial statement. \\
\texttt{OBJECT\_SELECTION\_CHOICE}     & Choice among competing entities. \\
\texttt{RELATION\_SELECTION\_CHOICE}   & Choice among competing relations between entities. \\
\texttt{ATTRIBUTE\_SELECTION\_CHOICE}  & Choice among competing attributes of an entity. \\
\bottomrule
\end{tabular}
\caption{\textbf{Tag taxonomy.} The 35 tags that the support LLM can assign to a task, in five groups; at least one tag per group is assigned.}
\label{tab:tags}
\end{table*}

\providecommand{\ph}[1]{\texttt{\{#1\}}}
\providecommand{\br}{\newline}
\providecommand{\gap}{\par\vspace{3pt}}
\providecommand{\dashes}{-{}-{}-}

\begin{table*}[p]
\centering
\scriptsize
\setlength{\tabcolsep}{4pt}
\begin{tabular}{@{}>{\raggedright\arraybackslash}p{0.11\textwidth}>{\raggedright\arraybackslash}p{0.17\textwidth}>{\raggedright\arraybackslash}p{0.67\textwidth}@{}}
\toprule
Task & Where it is used and why & Prompt \\
\midrule
Tagging &
Preparation, support LLM, once per task. Assigns the tag set $T(t)$ used by tag-based retrieval. &
\textbf{System.} You are an expert visual and spatial task classifier.\br
Analyze the input question and options, then select the most accurate tag(s) for EACH of the 5 categories defined below based strictly on their semantic descriptions.\br
TAXONOMY:\br
\ph{taxonomy}\br
INSTRUCTIONS:\br
1. Select at least one tag for every single category.\br
2. Base your choice strictly on the semantic descriptions in the taxonomy.\br
3. Respond EXCLUSIVELY with a valid JSON object mapping category names to lists of tag strings.\br
JSON Output Example:\br
\{"spatial\_geometric": ["SPATIAL\_2D", "RELATIVE\_POSITION"], "attributes\_comparisons": ["NO\_ATTRIBUTE\_REQUIRED"], "reasoning\_complexity": ["ZERO\_HOP"], "logic\_search": ["DIRECT\_EVALUATION"], "question\_format": ["RELATION\_SELECTION\_CHOICE"]\}\gap
\textbf{User.} Classify the following question and options across all 5 required sections.\br
Question: "\ph{question}"\br
Options:\br
\ph{options}\br
JSON Output: \\
\addlinespace
Style alignment &
Preparation, support LLM, once per context task and evaluation benchmark. Rewrites a synthetic question in the phrasing and option format of the benchmark. &
\textbf{System.} You are an expert VQA Dataset Style Converter.\br
Your task is to rewrite a source context question and its options to strictly match the format, phrasing style, and question structure of a target evaluation dataset.\br
CRITICAL INSTRUCTIONS:\br
1. Preserve the EXACT visual/spatial ground truth and semantic meaning of the source task.\br
2. Adapt the question phrasing and options format (e.g. convert open perspective questions to Yes/No or specific selection styles if the target style requires it).\br
3. Ensure 'answer\_letter' and 'answer\_text' match the new 'options' dictionary correctly.\br
4. Respond EXCLUSIVELY with a valid raw JSON object.\br
JSON Output Example:\br
\{"question": "Is the basketball located behind the laptop from the laptop's perspective?", "options": \{"A": "Yes", "B": "No"\}, "answer\_letter": "A", "answer\_text": "Yes"\}\gap
\textbf{User.} \dashes{} TARGET EVAL STYLE EXAMPLE \ph{i} \dashes\br
Question: "\ph{example\_question}"\br
Options: \ph{example\_options}\br
Answer: \ph{example\_answer\_letter} (\ph{example\_answer\_text})\br
\dashes{} SOURCE CONTEXT TASK TO REWRITE \dashes\br
Question: "\ph{question}"\br
Options: \ph{options}\br
Answer: \ph{answer\_letter} (\ph{answer\_text})\br
Rewrite the SOURCE CONTEXT TASK to strictly match the phrasing/structural style of the TARGET EVAL STYLE EXAMPLES.\br
JSON Output: \\
\midrule
Rationale generation &
Offline refinement, target VLM, $K$ times per context task. Produces the trajectories among which \method selects the rationale. &
\textbf{System.} You are an expert Visual Question Answering assistant specializing in spatial reasoning.\br
You will be provided with an image, a question, and multiple-choice options.\br
CRITICAL REQUIREMENT: You MUST reason step-by-step first. NEVER provide the final answer at the beginning of your response.\gap
\textbf{User.} TASK:\br
Find the correct answer by reasoning step-by-step through the visual evidence.\br
CRITICAL FORMAT RULES:\br
- START YOUR RESPONSE IMMEDIATELY with 'Step 1 (Spatial Grounding):'.\br
- DO NOT output 'Answer:' or any choice letter at the beginning.\br
- Strict line format: You MUST use the exact headers 'Step 1 (Spatial Grounding):', 'Step 2 (Spatial Projection):', 'Step 3 (Deduction):', and 'Answer:'.\br
- Provide the final answer ONLY on the very last line of your output.\br
INSTRUCTIONS:\br
1. Step 1 (Spatial Grounding): Locate key target objects mentioned in the question using estimated numerical bounding boxes in 0-1000 scale formatted as $[h_\text{min}, w_\text{min}, h_\text{max}, w_\text{max}]$ (Origin [0, 0] = TOP-LEFT, [1000, 1000] = BOTTOM-RIGHT). If precise coordinates are unavailable, describe relative spatial positions.\br
2. Step 2 (Spatial Projection): Analyze spatial relations: depth Z (foreground/background), overlap, occlusion, relative orientation, and reference frame transformations.\br
3. Step 3 (Deduction): Deduce the correct option step-by-step based strictly on the spatial evidence identified above.\br
4. Final line format ONLY: 'Answer: [LETTER]) [TEXT]'\br
\ph{image}\br
Question: \ph{question}\br
Options:\br
\ph{options}\br
Reasoning: \\
\addlinespace
Step By Step comparison &
For the creation of \cref{fig:rationale_with_visuals}, and comparison with \method &
\ph{image}\br
Question: \ph{question}\br
Options:\br
\ph{options}\br
Reason step by step, then give the final answer on the last line as Answer: [LETTER]) [TEXT].
Rationale:\\
\bottomrule
\end{tabular}
\caption{\textbf{Prompts of the preparation of tags and rationale extraction}. (\textbf{Top part}): Full prompt used for tagging and style alignment. In the style-alignment prompt the example block is repeated once per style example. (\textbf{Bottom part}): Full prompt for rationale extraction. Fields in braces are filled at run time.}
\label{tab:prompts_prep}
\end{table*}

\begin{figure}[t]
\centering
\begin{tcolorbox}[
  enhanced,
  colback=gray!5,
  colframe=gray!60,
  coltitle=black,
  colbacktitle=gray!20,
  title=\textbf{Rationale extraction prompt template},
  fonttitle=\small,
  fontupper=\footnotesize,
  boxrule=0.5pt,
  arc=2pt,
  left=4pt, right=4pt, top=3pt, bottom=3pt
]
\begin{enumerate}[leftmargin=*, label=\textbf{\arabic*.}, itemsep=2pt, topsep=0pt]
  \item \textbf{Step 1 (Spatial Grounding):} Locate key target objects mentioned in the question using estimated numerical bounding boxes in 0--1000 scale formatted as $[h_\text{min}, w_\text{min}, h_\text{max}, w_\text{max}]$ (Origin $[0, 0]$ = TOP-LEFT, $[1000, 1000]$ = BOTTOM-RIGHT). If precise coordinates are unavailable, describe relative spatial positions.
  \item \textbf{Step 2 (Spatial Projection):} Analyze spatial relations: depth $Z$ (foreground/background), overlap, occlusion, relative orientation, and reference frame transformations.
  \item \textbf{Step 3 (Deduction):} Deduce the correct option step-by-step based strictly on the spatial evidence identified above.
  \item \textbf{Final line format ONLY:} \texttt{Answer: [LETTER]) [TEXT]}
\end{enumerate}
\end{tcolorbox}
\caption{Structured prompt template used to elicit step-by-step spatial reasoning from in-context demonstrations.}
\label{fig:rationale_prompt}
\end{figure}

\section{Rationale extraction}
\label{sec:app_rationale}

In this section we provide the prompts used for rationale extraction (\cref{sec:app_standard} and \cref{sec:rationale_extraction_and_prompting}) and some qualitative examples (\cref{sec:qualitative_examples_of_rationales}) of the extracted rationales.

\subsection{Rationale extraction template}
\label{sec:app_standard}
The \textit{rationale}, described in Sec. 3.3.1, are generated with the instruction or prompt, reported in \cref{fig:rationale_prompt}, which defines the template that the worked-out examples should display.

\subsection{Rationale extraction and prompting}
\label{sec:rationale_extraction_and_prompting}
In the bottom part of \cref{tab:prompts_prep} we report the full prompt used in rationale extraction from the in-context samples. The prompt internally utilizes the template described in \cref{sec:app_standard}.

\begin{figure*}[t]
\centering
\footnotesize
\begin{minipage}[t]{0.485\textwidth} 
\vspace{0pt}
\begin{tcolorbox}[
    colback=blue!4,
    colframe=blue!40!black,
    boxrule=0.5pt,
    arc=2mm,
    left=2mm,
    right=2mm,
    top=2mm,
    bottom=2mm
]
\begin{minipage}[t]{0.24\linewidth}\vspace{0pt}\includegraphics[width=\linewidth]{figs/ex/vqa_scene_000000.png}\end{minipage}\hfill
\begin{minipage}[t]{0.73\linewidth}\vspace{0pt}
\textbf{Question.} What is the spatial position of the square in relation to the center of the image?\\
A) above the center\quad B) to the right of the center\quad C) below the center\quad \textbf{D) at the center}
\end{minipage}
\end{tcolorbox}
\smallskip
\begin{tcolorbox}[
    enhanced,
    frame hidden,
    borderline west={2pt}{0pt}{red!60!black},
    colback=red!4,
    sharp corners,
    left=3mm, right=2mm, top=1.5mm, bottom=1.5mm
]
\textbf{Rationale from prompt ``Reason step by step''}\\[1pt]
Step 1: Identify the center of the image.\\
Step 2: Observe the position of the square in relation to the center.\\
Step 3: Determine the correct option based on the square's position.\\
\textcolor{red!60!black}{\textbf{Answer: B) The square is to the right of the center.}}
\end{tcolorbox}
\smallskip
\begin{tcolorbox}[
    enhanced,
    frame hidden,
    borderline west={2pt}{0pt}{green!45!black},
    colback=green!4,
    sharp corners,
    left=3mm, right=2mm, top=1.5mm, bottom=1.5mm
]
\textbf{Rationale extracted by \method}\\
Step 1 (Spatial Grounding): The square is centrally located in the image.\\
Step 2 (Spatial Projection): The square is neither above, below, nor to the right of the center, as it is centrally placed.\\
Step 3 (Deduction): Based on the spatial evidence, the square is at the center of the image.\\
\textcolor{green!45!black}{\textbf{Answer: D) The square is at the center.}}
\end{tcolorbox}
\end{minipage}
\hfill
\begin{minipage}[t]{0.485\textwidth} 
\vspace{0pt}
\begin{tcolorbox}[
    colback=blue!4,
    colframe=blue!40!black,
    boxrule=0.5pt,
    arc=2mm,
    left=2mm,
    right=2mm,
    top=2mm,
    bottom=2mm
]
\begin{minipage}[t]{0.24\linewidth}\vspace{0pt}\includegraphics[width=\linewidth]{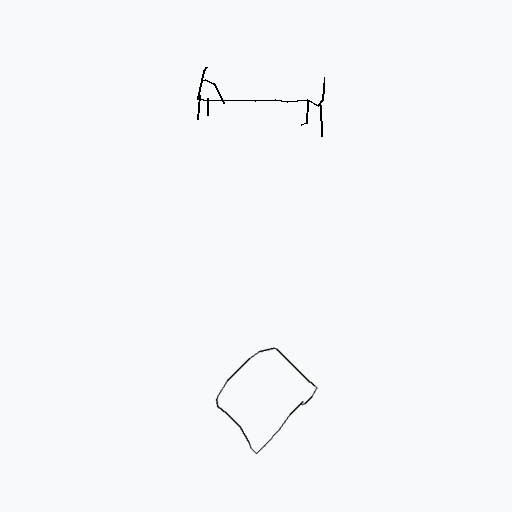}\end{minipage}\hfill
\begin{minipage}[t]{0.73\linewidth}\vspace{0pt}
\textbf{Question.} What is the spatial relationship of the square in relation to the reference point in the image?\\
A) is right of \quad B) above \quad \textbf{C) below}\quad D) is centered on.
\end{minipage}
\end{tcolorbox}
\smallskip
\begin{tcolorbox}[
    enhanced,
    frame hidden,
    borderline west={2pt}{0pt}{red!60!black},
    colback=red!4,
    sharp corners,
    left=3mm, right=2mm, top=1.5mm, bottom=1.5mm
]
\textbf{Rationale from prompt ``Reason step by step''}\\
Step 1: Identify the reference point in the image.\\
The reference point is the line with the three vertical lines on the left side of the image.\\
Step 2: Identify the square in the image.\\
The square is the shape on the right side of the image.\\
Step 3: Determine the spatial relationship between the reference point and the square.\\
The square is located to the right of the reference point.\\
\textcolor{red!60!black}{\textbf{answer: A) The square is right of the reference point.}}
\end{tcolorbox}
\smallskip
\begin{tcolorbox}[
    enhanced,
    frame hidden,
    borderline west={2pt}{0pt}{green!45!black},
    colback=green!4,
    sharp corners,
    left=3mm, right=2mm, top=1.5mm, bottom=1.5mm
]
\textbf{Rationale extracted by \method}\\
Step 1 (Spatial Grounding): Identify the reference point and the square in the image. The reference point is located at the top-left corner of the image, and the square is located at the bottom-right corner.\\
Step 2 (Spatial Projection): Analyze the spatial relations. The square is below the reference point, and there is no overlap or occlusion between them. The relative orientation shows that the square is diagonally opposite to the reference point.\\
Step 3 (Deduction): Based on the spatial evidence, the square is below the reference point.\\
\textcolor{green!45!black}{\textbf{Answer: C) The square is below the reference point.}}
\end{tcolorbox}
\end{minipage}
\caption{\textbf{Comparison of extracted rationales}. We used Phi-3.5 for generating the rationales; correct option in bold; verbatim outputs, options abbreviated. When asked only to reason step by step, the model states an option, wrongly on both, with simple reasoning in the generated rationales. The rationales extracted by \method localize the objects, state their relation, and deduce the option from it.
}
\label{fig:rationale_with_visuals}
\end{figure*}
\begin{table*}[t]
\centering
\footnotesize
\setlength{\tabcolsep}{4pt}
\begin{tabular}{@{}>{\raggedright\arraybackslash}p{0.27\textwidth}>{\raggedright\arraybackslash}p{0.47\textwidth}>{\raggedright\arraybackslash}p{0.19\textwidth}@{}}
\toprule
In-context sample & Extracted rationale & What it shows \\
\midrule
\rowcolor{gray!10}\textbf{Primitive}.
What is the spatial relationship of the pentagon in relation to the reference point in the image?\newline
A) The pentagon is in the center.\newline
B) The pentagon is on the left.\newline
C) The pentagon is below.\newline
\textcolor{green!50!black}{\textbf{D) The pentagon is above.}}
&
\textbf{Model}: Qwen2-VL\newline
\textbf{Step 1 (Spatial Grounding):} The pentagon is located at [200, 100, 500, 300] $[h_\text{min}, w_\text{min}, h_\text{max}, w_\text{max}]$. The reference point is at [500, 500, 500, 500].\newline
\textbf{Step 2 (Spatial Projection):} The pentagon is positioned above the reference point. There is no overlap or occlusion between the pentagon and the reference point. The reference point is at the center of the image, while the pentagon is above it.\newline
\textbf{Step 3 (Deduction):} The pentagon is not in the center, left, or below the reference point. The pentagon is located above the reference point.\newline
\textbf{Answer}: D) The pentagon is above.
& \hfill \newline
Grounding with boxes on the requested scale; the implicit reference point is made explicit; deduction by exclusion. 16 of 16 trajectories agree. \\
\addlinespace
\textbf{QuickDraw}.
What is the spatial relationship between the line and the ambulance in the image?\newline
\textcolor{green!50!black}{\textbf{A) The line is above the ambulance.}}\newline
B) The line is below the ambulance.\newline
C) The line is to the left of the ambulance.\newline
D) The line is below and to the left of the ambulance.
&
\textbf{Model}: Phi-3.5-V\newline
\textbf{Step 1 (Spatial Grounding):} Identify the line and the ambulance. The line is located above the ambulance in the image. The line's position is estimated to be around [0.25, 0.6, 0.45, 0.65] and the ambulance's position is around [0.49, 0.5, 0.68, 0.65].\newline
\textbf{Step 2 (Spatial Projection):} Analyze the spatial relations. The line is above the ambulance, with no overlap or occlusion. The relative orientation is such that the line is perpendicular to the ambulance.\newline
\textbf{Step 3 (Deduction):} Based on the spatial evidence, the line is above the ambulance, which corresponds to option A.\newline
\textbf{Answer}: A) The line is above the ambulance.
& \hfill \newline
Grounding with boxes, but on a $0$--$1$ scale and not on the requested one; the relation follows from the vertical coordinates. 10 of 16 trajectories agree. \\
\addlinespace
\rowcolor{gray!10}\textbf{Blender}.
What is the spatial relationship between the laptop and the basketball in the image?\newline
\textcolor{green!50!black}{\textbf{A) The laptop is left of the basketball.}}\newline
B) The laptop is behind the basketball.\newline
C) The laptop is above the basketball.\newline
D) The laptop is below the basketball.
&
\textbf{Model}: LLaVA-1.6\newline
\textbf{Step 1 (Spatial Grounding):} The laptop is located at [0.120, 0.656, 0.228, 0.783] and the basketball is located at [0.508, 0.665, 0.644, 0.806].\newline
\textbf{Step 2 (Spatial Projection):} The laptop is in the foreground, while the basketball is in the background. The laptop is to the left of the basketball.\newline
\textbf{Step 3 (Deduction):} Based on the spatial relationship and the position of the laptop and the basketball in the image, the correct \textbf{answer} is A) The laptop is left of the basketball.
&\hfill \newline
Grounding with boxes on a $0$--$1$ scale and with the horizontal coordinate first, unlike the requested format; depth and lateral position are stated separately. 12 of 16 trajectories agree. \\
\addlinespace
\textbf{CLEVR}.
What is the shape of the big blue object in relation to the metal object behind the rubber cube?\newline
A) The big blue object has the same shape as the metal object.\newline
\textcolor{green!50!black}{\textbf{B) The big blue object does not have the same shape as the metal object.}}
&
\textbf{Model}: Qwen2.5-VL\newline
\textbf{Step 1 (Spatial Grounding):} The big blue object is a cube, and the metal object behind the rubber cube appears to be a small sphere.\newline
\textbf{Step 2 (Spatial Projection):} The big blue cube is in the foreground, while the small metal sphere is in the background. There is no overlap or occlusion between them, and they are not oriented in the same way.\newline
\textbf{Step 3 (Deduction):} The big blue object is a cube, and the metal object is a sphere. Cubes and spheres have different shapes.\newline
\textbf{Answer}: B) The big blue object does not have the same shape as the metal object.
&\hfill \newline
Grounding by description, without coordinates, on an attribute question: the objects are identified through a spatial reference and the deduction compares their attributes. 16 of 16 trajectories agree. \\
\bottomrule
\end{tabular}
\caption{\textbf{Examples of extracted rationales from in-context samples}. Synthetic in-context samples, one per dataset, in the first column and the correct option in \textcolor{green!50!black}{\textbf{green bold}}; verbatim outputs of the model, indicated by model name, in the second column. The last column states what each example illustrates and how many of the $K{=}16$ sampled trajectories reach the same answer.}
\label{tab:rationale_examples}
\end{table*}

\subsection{Qualitative examples of rationales}
\label{sec:qualitative_examples_of_rationales}
In \cref{tab:rationale_examples} we show four rationales extracted with the prompt described in \cref{sec:rationale_extraction_and_prompting}, one for each synthetic source and using a different model.
They illustrate the two forms of spatial grounding allowed by the template, with estimated boxes (first three rows) or by description when the model does not commit to coordinates (last row), and how spatial projection and deduction build on it: the relation is read from the positions, depth and occlusion are stated explicitly, and the option is derived from that evidence, in some cases by excluding the alternatives.
The examples also show the limits of the template: models do not always respect the requested format of the boxes, and the template is applied as is to questions that are not strictly spatial. 

In \cref{fig:rationale_with_visuals} we compare the rationales extracted by a simple prompt of the nature ``reason step by step" with the prompt used by \method. For both the examples, we observe that simple prompts are not able to generate precise rationales and eventually outputting incorrect ground truth answers, underscoring the importance of prompt templates used by \method. The higher performance by \method is attributed to detailed and factually correct reasoning traces, which are exploited by the model during inference.

\section{Experimental setup and results}
\label{sec:app_results}

\subsection{Inference prompts}
\label{sec:inference_prompts}
\begin{table*}[p]
\centering
\scriptsize
\setlength{\tabcolsep}{4pt}
\begin{tabular}{@{}>{\raggedright\arraybackslash}p{0.11\textwidth}>{\raggedright\arraybackslash}p{0.17\textwidth}>{\raggedright\arraybackslash}p{0.67\textwidth}@{}}
\toprule
Prompt & Where it is used and why & Text \\
\midrule
\rowcolor{gray!10}
Inference system prompt &
Inference, target VLM, every method. Fixes the role and the layout of examples, query, and images. &
You are an expert Visual Question Answering (VQA) assistant specializing in spatial awareness and scene understanding.\br
INSTRUCTIONS:\br
1. You will receive multiple-choice questions regarding attached images.\br
2. If example questions ('\dashes{} EXAMPLE X \dashes') are provided, use them as guidance for the task pattern.\br
3. Focus your final decision strictly on the '\dashes{} TARGET QUESTION \dashes'.\br
4. Images are referenced sequentially as Image \#1, Image \#2, etc., matching the provided image attachments in order. \\
\addlinespace
Direct instruction &
Inference, ZS and ICL. Opens the user prompt and asks for the option letter alone; the first sentence is present only with demonstrations. &
The \dashes{} EXAMPLE \dashes{} blocks are solved questions of the same kind as the \dashes{} TARGET QUESTION \dashes.\br
Please answer with ONLY the correct option letter (\ph{letters}). \\
\addlinespace
\rowcolor{gray!10}
Reasoning instruction &
Inference, ZS-R, ICL-R, and \method. Opens the user prompt and asks for a rationale in three steps before the answer. &
TASK:\br
Find the correct answer for the \dashes{} TARGET QUESTION \dashes{} by reasoning step-by-step through the visual evidence. Use the \dashes{} EXAMPLE \dashes{} as a guide ONLY for your reasoning.\br
INSTRUCTIONS:\br
1. Step 1 (Spatial Grounding): Locate key target objects mentioned in the question using estimated numerical bounding boxes in 0-1000 scale formatted as [ymin, xmin, ymax, xmax] (Origin [0, 0] = TOP-LEFT, [1000, 1000] = BOTTOM-RIGHT). If precise coordinates are unavailable, describe relative spatial positions.\br
2. Step 2 (Spatial Projection): Analyze spatial relations: depth Z (foreground/background), overlap, occlusion, relative orientation, and reference frame transformations.\br
3. Step 3 (Deduction): Deduce the correct option step-by-step based strictly on the spatial evidence identified above.\br
4. Final line format ONLY: 'Answer: [LETTER]) [TEXT]' \\
\addlinespace
Demonstration block &
Inference, one block per demonstration, after the instruction. Its content is what distinguishes the three in-context methods; the image lines are present only with multimodal demonstrations. &
\textbf{ICL.} \dashes{} EXAMPLE \ph{i} \dashes\br
Image \#\ph{n}:\br
\ph{image}\br
Question: \ph{question}\br
Options:\br
\ph{options}\br
Answer: \ph{answer\_letter}\gap
\textbf{ICL-R.} As for ICL, with the last line replaced by\br
Answer: \ph{answer\_letter}) \ph{answer\_text}\gap
\textbf{\method.} \dashes{} EXAMPLE \ph{i} \dashes\br
Image \#\ph{n}:\br
\ph{image}\br
Question: \ph{question}\br
Rationale: \ph{rationale} \\
\addlinespace
\rowcolor{gray!10}
Target block &
Inference, every method, at the end of the user prompt. Presents the query; the last line is ``Answer:'' with the direct instruction and ``Rationale:'' with the reasoning instruction. &
\dashes{} TARGET QUESTION \dashes\br
Image \#\ph{n}:\br
\ph{image}\br
Question: \ph{question}\br
Options:\br
\ph{options}\br
Answer: \quad\textit{or}\quad Rationale: \\
\bottomrule
\end{tabular}
\caption{\textbf{Prompts used at inference}, verbatim. The user prompt is the concatenation of one instruction, the demonstration blocks (if any), and the target block. Fields in braces are filled at run time; \ph{letters} lists the option letters of the query (\eg ``A, B, C, or D'') and \ph{options} one option per line as ``A) text''.}
\label{tab:prompts_inf}
\end{table*} 
In \cref{tab:prompts_inf} we report a complete set of prompts used during inference by both \method and all the baselines considered in the paper.

\subsection{Detailed experiments supporting ablations}
This section collects the tables and figures that support the statements of Sec. 4.3: the ablation on the sampling budget (\cref{tab:k,fig:reach}), the retrieval signal (\cref{fig:retr}), the source of the demonstrations (\cref{tab:ctx}), and the split of \method by modality of the demonstrations (\cref{tab:main_modality}).
In \cref{fig:retr}, for ICL-R every similarity signal stays within one point of random sampling, with the exception of LLaVA on EmbSpatial-Bench ($+1.4$ with tags and $+3.0$ with text embeddings).
In Fig. 4 of the main paper, \emph{above} and \emph{left} improve markedly for Qwen2-VL ($+11.2$, $+13.7$) and LLaVA ($+33.5$, $+16.5$).

\begin{table*}[t]
\centering
\footnotesize
\setlength{\tabcolsep}{3.4pt}
\providecolor{scorebg}{gray}{0.90}
\begin{subtable}[t]{0.485\textwidth}
\centering
\begin{adjustbox}{max width=\linewidth}
\begin{tabular}{@{}l cccc cccc@{}}
\toprule
 & \multicolumn{4}{c}{Text-only} & \multicolumn{4}{c}{Multimodal} \\
\cmidrule(lr){2-5}\cmidrule(lr){6-9}
Model & $K{=}1$ & $4$ & $8$ & $16$ & $K{=}1$ & $4$ & $8$ & $16$ \\
\midrule
\rowcolor{gray!10}\multicolumn{9}{@{}c}{\emph{EmbSpatial}} \\
Qwen2-VL & 61.1 & \textbf{61.8} & 60.4 & 61.5 & 61.8 & 62.3 & \textbf{64.0} & 62.5 \\
Qwen2.5-VL & 66.7 & 66.6 & \textbf{67.0} & 66.8 & \textbf{67.3} & 65.4 & 66.4 & 66.3 \\
LLaVA-1.6 & \textbf{59.0} & 58.8 & 57.5 & 57.5 & 54.6 & 54.2 & 54.2 & \textbf{55.7} \\
Phi-3.5-V & 54.9 & \textbf{55.9} & 53.8 & 54.9 & \textbf{55.9} & 54.0 & 53.4 & 53.5 \\
\midrule
\rowcolor{gray!10}\multicolumn{9}{@{}c}{\emph{SpatialMQA}} \\
Qwen2-VL & 35.0 & 36.7 & \textbf{37.3} & 36.2 & 37.4 & 35.7 & \textbf{38.1} & 36.6 \\
Qwen2.5-VL & 39.8 & 40.0 & \textbf{40.3} & 39.2 & \textbf{39.9} & 39.1 & 39.4 & 39.0 \\
LLaVA-1.6 & 33.2 & \textbf{33.4} & 32.2 & 32.9 & 30.8 & 30.0 & 30.3 & \textbf{31.2} \\
Phi-3.5-V & 34.0 & 34.3 & 34.0 & \textbf{34.4} & 34.4 & \textbf{35.5} & 35.1 & 34.4 \\
\bottomrule
\end{tabular}
\end{adjustbox}
\caption{Evaluation accuracy vs.\ trajectories $K$ (peak over the other axes).}
\end{subtable}\hfill
\begin{subtable}[t]{0.485\textwidth}
\centering
\begin{adjustbox}{max width=\linewidth}
\begin{tabular}{@{}l cccc cccc@{}}
\toprule
 & \multicolumn{4}{c}{AC} & \multicolumn{4}{c}{SG} \\
\cmidrule(lr){2-5}\cmidrule(lr){6-9}
Model & $K{=}1$ & $4$ & $8$ & $16$ & $K{=}1$ & $4$ & $8$ & $16$ \\
\midrule
Qwen2-VL & 63.3 & 63.3 & 64.8 & \textbf{66.5} & 63.3 & 81.5 & 88.2 & \textbf{93.1} \\
Qwen2.5-VL & 67.6 & 69.3 & \textbf{70.2} & 70.1 & 67.6 & 81.4 & 86.4 & \textbf{89.6} \\
LLaVA-1.6 & 46.0 & 47.1 & 47.7 & \textbf{49.3} & 46.0 & 75.3 & 86.4 & \textbf{93.9} \\
Phi-3.5-V & 53.2 & 54.5 & 56.7 & \textbf{58.3} & 53.2 & 78.0 & 86.7 & \textbf{92.4} \\
\bottomrule
\end{tabular}
\end{adjustbox}
\caption{Context-pool accuracy vs.\ $K$ (SG: $\ge$1 correct trajectory; AC: vote correct).}
\end{subtable}
\caption{\textbf{Ablation on the number of trajectories $K$.} (a) SCoRE accuracy (\%) with text-only and multimodal demonstrations. (b) Accuracy (\%) on the context pool, averaged over the four sources and the two alignment targets. Best per row and block in bold.}
\label{tab:k}
\end{table*}

\begin{figure*}[t]
\centering
\setlength{\tabcolsep}{1pt}
\begin{tabular}{@{}cccc@{}}
\footnotesize Qwen2-VL & \footnotesize Qwen2.5-VL & \footnotesize LLaVA-1.6 & \footnotesize Phi-3.5-V \\
\includegraphics[width=0.245\textwidth]{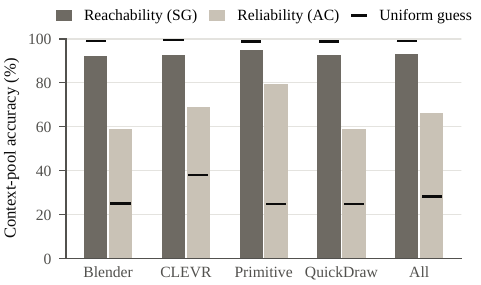} &
\includegraphics[width=0.245\textwidth]{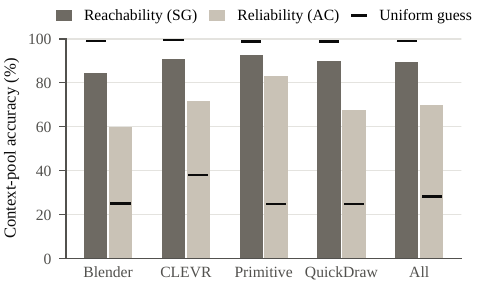} &
\includegraphics[width=0.245\textwidth]{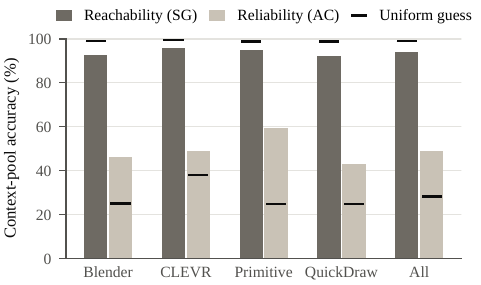} &
\includegraphics[width=0.245\textwidth]{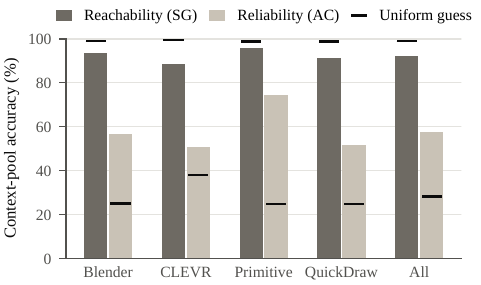}
\end{tabular}
\caption{\textbf{Reachability vs.\ reliability of the context pool} for each source of demonstrations (All: union of the four). Reachability: share of context tasks with at least one correct trajectory among $K$, the quantity SG relies on; reliability: share whose majority vote is correct, the quantity AC relies on; both at their best $K$ and averaged over the two alignment targets. Black ticks mark the same quantities for a uniform random guesser.}
\label{fig:reach}
\end{figure*}

\begin{figure*}[t]
\centering
\setlength{\tabcolsep}{1pt}
\begin{tabular}{@{}cccc@{}}
\footnotesize \method, EmbSpatial & \footnotesize \method, SpatialMQA & \footnotesize ICL-R, EmbSpatial & \footnotesize ICL-R, SpatialMQA \\
\includegraphics[width=0.245\textwidth]{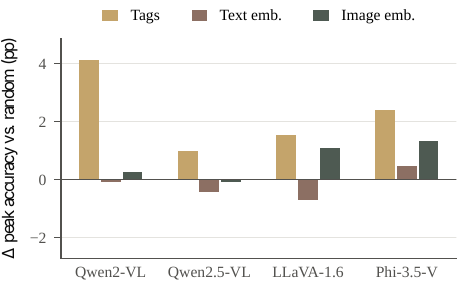} &
\includegraphics[width=0.245\textwidth]{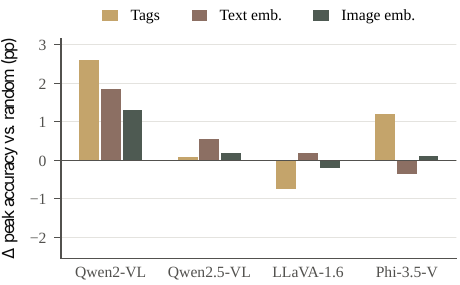} &
\includegraphics[width=0.245\textwidth]{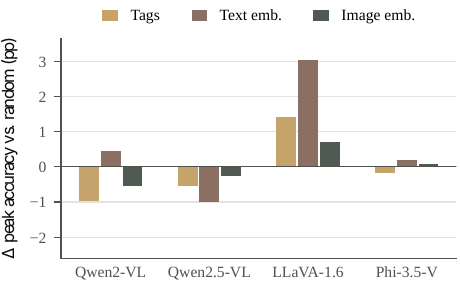} &
\includegraphics[width=0.245\textwidth]{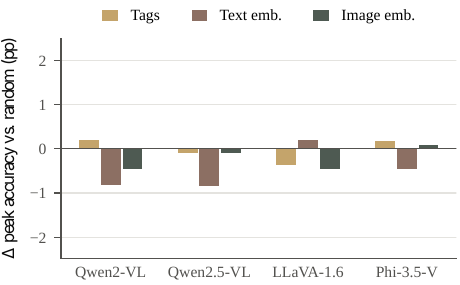}
\end{tabular}
\caption{\textbf{Effect of the retrieval signal.} Difference in peak accuracy (points) between demonstrations retrieved by tag overlap, text embedding, or image embedding and randomly sampled demonstrations. Bars within about two points indicate that the signal adds little over random selection.}
\label{fig:retr}
\end{figure*}

\begin{table*}[t]
\centering
\footnotesize
\setlength{\tabcolsep}{2.2pt}
\providecolor{scorebg}{gray}{0.90}
\begin{subtable}[t]{0.485\textwidth}
\centering
\begin{adjustbox}{max width=\linewidth}
\begin{tabular}{@{}ll ccccc@{}}
\toprule
Model & Method & Blender & CLEVR & Primitive & QuickDraw & All \\
\midrule
 & ICL & 59.4 & 61.3 & 61.2 & \textbf{62.1} & 61.7 \\
 & ICL-R & 58.6 & 59.3 & 58.8 & \textbf{59.8} & 59.6 \\
\rowcolor{scorebg}\cellcolor{white}\multirow{-3}{*}{Qwen2-VL} & SCoRE & 59.9 & 60.4 & 61.7 & 62.5 & \textbf{64.0} \\
\midrule
 & ICL & 67.6 & 68.5 & \textbf{69.2} & 68.2 & 68.7 \\
 & ICL-R & 65.7 & \textbf{66.8} & 66.6 & 66.3 & 64.9 \\
\rowcolor{scorebg}\cellcolor{white}\multirow{-3}{*}{Qwen2.5-VL} & SCoRE & 64.9 & 66.1 & \textbf{67.3} & 67.0 & 66.6 \\
\midrule
 & ICL & 44.9 & 45.6 & 44.0 & \textbf{45.9} & \textbf{45.9} \\
 & ICL-R & 41.5 & 39.9 & 42.2 & 42.5 & \textbf{43.2} \\
\rowcolor{scorebg}\cellcolor{white}\multirow{-3}{*}{LLaVA-1.6} & SCoRE & 58.8 & 57.2 & \textbf{59.0} & 58.5 & 57.1 \\
\midrule
 & ICL & 52.8 & 52.9 & 52.8 & \textbf{53.5} & 52.2 \\
 & ICL-R & 52.5 & \textbf{54.1} & 53.9 & 54.0 & 52.8 \\
\rowcolor{scorebg}\cellcolor{white}\multirow{-3}{*}{Phi-3.5-V} & SCoRE & \textbf{55.9} & 55.9 & 54.0 & 54.9 & 54.2 \\
\bottomrule
\end{tabular}
\end{adjustbox}
\caption{EmbSpatial}
\end{subtable}\hfill
\begin{subtable}[t]{0.485\textwidth}
\centering
\begin{adjustbox}{max width=\linewidth}
\begin{tabular}{@{}ll ccccc@{}}
\toprule
Model & Method & Blender & CLEVR & Primitive & QuickDraw & All \\
\midrule
 & ICL & 31.6 & \textbf{32.6} & 31.9 & 32.3 & 31.6 \\
 & ICL-R & \textbf{36.3} & 34.9 & 35.3 & 35.7 & 36.0 \\
\rowcolor{scorebg}\cellcolor{white}\multirow{-3}{*}{Qwen2-VL} & SCoRE & \textbf{38.1} & 36.3 & 37.8 & 36.1 & 37.3 \\
\midrule
 & ICL & 36.0 & 35.8 & 37.1 & \textbf{37.3} & 36.8 \\
 & ICL-R & 40.1 & 40.1 & 39.3 & \textbf{40.1} & 39.6 \\
\rowcolor{scorebg}\cellcolor{white}\multirow{-3}{*}{Qwen2.5-VL} & SCoRE & \textbf{40.3} & 39.8 & 40.0 & 39.1 & 39.3 \\
\midrule
 & ICL & 30.1 & 30.6 & 30.6 & \textbf{30.7} & \textbf{30.7} \\
 & ICL-R & 28.2 & \textbf{28.8} & 28.6 & 28.2 & 28.0 \\
\rowcolor{scorebg}\cellcolor{white}\multirow{-3}{*}{LLaVA-1.6} & SCoRE & 32.2 & 32.4 & 33.2 & \textbf{33.4} & 32.7 \\
\midrule
 & ICL & 29.7 & \textbf{31.6} & 30.9 & 30.9 & 30.3 \\
 & ICL-R & 33.0 & 33.8 & \textbf{34.0} & 33.1 & 33.8 \\
\rowcolor{scorebg}\cellcolor{white}\multirow{-3}{*}{Phi-3.5-V} & SCoRE & 34.4 & \textbf{35.5} & 34.4 & 35.1 & 34.4 \\
\bottomrule
\end{tabular}
\end{adjustbox}
\caption{SpatialMQA}
\end{subtable}
\caption{\textbf{Context-source ablation.} Peak accuracy (\%) per source of the demonstrations (All: union of the four sources). SCoRE shaded; best per row in bold.}
\label{tab:ctx}
\end{table*}

\begin{table*}[t]
\centering
\footnotesize
\setlength{\tabcolsep}{3.4pt}
\providecolor{scorebg}{gray}{0.90}
\begin{adjustbox}{max width=\linewidth}
\begin{tabular}{@{}ll cccc>{\columncolor{scorebg}}c>{\columncolor{scorebg}}c cccc>{\columncolor{scorebg}}c>{\columncolor{scorebg}}c@{}}
\toprule
 & & \multicolumn{6}{c}{EmbSpatial} & \multicolumn{6}{c}{SpatialMQA} \\
\cmidrule(lr){3-8}\cmidrule(lr){9-14}
 & & \multicolumn{2}{c}{Zero-shot} & \multicolumn{2}{c}{ICL} & \multicolumn{2}{>{\columncolor{scorebg}}c}{SCoRE} & \multicolumn{2}{c}{Zero-shot} & \multicolumn{2}{c}{ICL} & \multicolumn{2}{>{\columncolor{scorebg}}c}{SCoRE} \\
\cmidrule(lr){3-4}\cmidrule(lr){5-6}\cmidrule(lr){7-8}\cmidrule(lr){9-10}\cmidrule(lr){11-12}\cmidrule(lr){13-14}
 & Model & Dir. & Reas. & Dir. & Reas. & Text & Img. & Dir. & Reas. & Dir. & Reas. & Text & Img. \\
\midrule
\multirow{4}{*}{\rotatebox{90}{Peak}} & Qwen2-VL & 60.7 & 60.4 & 62.1 & 59.8 & 61.8 & \textbf{64.0} & 31.0 & 32.4 & 32.6 & 36.3 & 37.3 & \textbf{38.1} \\
 & Qwen2.5-VL & 67.2 & 62.2 & \textbf{69.2} & 66.8 & 67.0 & 67.3 & 35.9 & 37.7 & 37.3 & 40.1 & \textbf{40.3} & 39.9 \\
 & LLaVA-1.6 & 40.8 & 41.5 & 45.9 & 43.2 & \textbf{59.0} & 55.7 & 32.4 & 25.7 & 30.7 & 28.8 & \textbf{33.4} & 31.2 \\
 & Phi-3.5-V & 53.6 & 52.9 & 53.5 & 54.1 & 55.9 & \textbf{55.9} & 30.9 & 31.8 & 31.6 & 34.0 & 34.4 & \textbf{35.5} \\
\midrule
\multirow{4}{*}{\rotatebox{90}{Mean}} & Qwen2-VL &  &  & \textbf{58.9} & 45.1 & 56.2 & 56.9 &  &  & 30.2 & \textbf{33.2} & 32.4 & 33.0 \\
 & Qwen2.5-VL &  &  & \textbf{66.6} & 63.4 & 63.3 & 63.0 &  &  & 35.4 & \textbf{37.3} & 36.4 & 36.1 \\
 & LLaVA-1.6 &  &  & 40.9 & 30.4 & \textbf{52.5} & 44.3 &  &  & \textbf{29.3} & 25.2 & 29.2 & 25.7 \\
 & Phi-3.5-V &  &  & 50.1 & \textbf{50.3} & 49.9 & 49.2 &  &  & 28.9 & \textbf{31.0} & 30.4 & \textbf{31.0} \\
\bottomrule
\end{tabular}
\end{adjustbox}
\caption{\textbf{Accuracy (\%) of SCoRE and baselines.} Peak: best configuration of each method (context source, shots, images, retrieval and, for SCoRE, $K$); Mean: average over the same configurations (zero-shot has a single configuration). SCoRE split by demonstrations without (Text) and with (Img.) images, best over AC and SG. SCoRE shaded; best per row and dataset in bold. Chance: EmbSpatial 25.0, SpatialMQA 27.1.}
\label{tab:main_modality}
\end{table*}

In \cref{fig:reach}, the majority vote is well above the uniform level on every source and most reliable on the simplest one, Primitive, where the gap between reachability and reliability is $20.6$ points against $31.5$ to $36.2$ elsewhere.

\subsection{Sampling budget and context-pool reliability}
\label{sec:cost}

\begin{figure*}[t]
\centering
\includegraphics[width=0.92\textwidth]{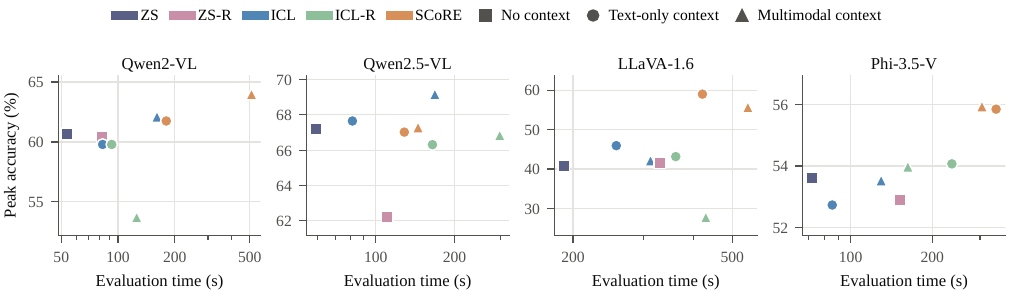}
\caption{\textbf{Cost--benefit on EmbSpatial-Bench.} Peak accuracy against wall-clock evaluation time (log scale), one panel per model. For the in-context methods the best text-only (circle) and the best multimodal (triangle) configuration are shown; squares are the zero-shot baselines. The one-off refinement of the context pool is not included.}
\label{fig:cost}
\end{figure*}

Reasoning lengthens every answer and worked examples lengthen every prompt, so the accuracy of \method has a price at inference (\cref{fig:cost}).
On EmbSpatial-Bench its best configurations take between $145$ and $511$ seconds for the whole test part, against $54$ to $190$ seconds for direct zero-shot answering.
The cost is again a matter of calibration: for Qwen2-VL the best configuration uses eight multimodal demonstrations and takes $511$ seconds, while its best text-only configuration is $2.2$ points lower and takes $180$.
The refinement of the pool, $K$ generations for each of the 1{,}179 context tasks, is paid once per model and benchmark and is reused by every configuration, which is one more reason to prefer small values of $K$.

\end{document}